\documentclass{article}

\usepackage[dvipsnames]{xcolor}

\usepackage[left=1in,right=1in,top=1in,footskip=25pt]{geometry} 
\usepackage{setspace}
\usepackage{amsmath,amsthm,amssymb,amsfonts}
\usepackage{mathtools}

\usepackage{etoolbox}
\usepackage{datagidx}

\usepackage{enumitem}
\usepackage{dsfont}
\usepackage{centernot}

\usepackage{wrapfig}
\usepackage{graphics}

\usepackage{multirow}
\usepackage{arydshln}

\newtheorem{theorem}{Theorem}
\newtheorem{lemma}[theorem]{Lemma}
\newtheorem{proposition}{Proposition}
\newtheorem{example}{Example}
\newtheorem{remark}{Remark}

\usepackage{algorithm}
\usepackage{algorithmic}
\usepackage[linesnumbered,ruled,vlined,algo2e]{algorithm2e}

\usepackage{chngcntr}

\usepackage{tikz}
\usetikzlibrary{trees}

\usepackage[utf8]{inputenc}
\usepackage{blindtext}

\usepackage{appendix} 
\usepackage{titlesec}
\usepackage{caption}

\usepackage{authblk}

\usepackage[authoryear,round]{natbib}
\usepackage[colorlinks,allcolors=black,hypertexnames=false]{hyperref}

\usepackage[capitalise,sort&compress,noabbrev]{cleveref}
\usepackage{autonum}

\def\bfA{\mathbf{A}}

\def\bfL{\mathbf{L}}
\def\bfM{\mathbf{M}}

\def\bfP{\mathbf{P}}

\def\bfS{\mathbf{S}}

\def\bfW{\mathbf{W}}

\def\bfa{\mathbf{a}}

\def\bfc{\mathbf{c}}

\def\bfe{\mathbf{e}}

\def\bfg{\mathbf{g}}

\def\bfk{\mathbf{k}}

\def\bfu{\mathbf{u}}
\def\bfv{\mathbf{v}}
\def\bfw{\mathbf{w}}
\def\bfx{\mathbf{x}}
\def\bfy{\mathbf{y}}
\def\bfz{\mathbf{z}}

\def\bbE{\mathbb{E}}

\def\bbR{\mathbb{R}}

\def\calA{\mathcal{A}}

\def\calL{\mathcal{L}}

\def\calR{\mathcal{R}}

\def\calZ{\mathcal{Z}}

\newcommand{\email}[1]{\href{mailto:#1}{#1}}
\renewcommand{\hat}{\widehat}

\def\bftheta{\boldsymbol{\theta}}
\def\htheta{\hat{\bftheta}}
\def\bfeta{\boldsymbol{\eta}}
\def\bfalpha{\boldsymbol{\alpha}}
\def\bfvt{\boldsymbol{\vartheta}}

\newcommand{\fr}[1]{\frac{1}{#1}}
\newcommand{\lr}[1]{\left(#1\right)}

\newcommand{\snorm}[1]{\lVert #1 \rVert}
\newcommand{\norm}[1]{\left\lVert #1 \right\rVert} 

\DeclareMathOperator*{\diag}{diag}
\DeclareMathOperator*{\argmin}{argmin}
\DeclareMathOperator*{\minimize}{minimize}
\newcommand{\Argmin}[1]{\underset{#1}{\argmin\ }}
\DeclareMathOperator*{\argmax}{argmax}
\newcommand{\Argmax}[1]{\underset{#1}{\argmax\ }}

\def\bfo{\boldsymbol{0}}
\def\onevec{\mathbf{1}}

\def\Dun{D^{(1)}} 
\def\Dk{D^{(k)}}
\def\Dkk{D^{(k+1)}}
\def\Dkt{\lr{\Dk}^{\top}}
\def\Dkkt{\lr{\Dkk}^{\top}}

\def\gDeltakk{\Delta^{(k+1)}}

\newcommand{\resvar}{\sigma_{\varepsilon}^2}
\newcommand{\resvart}{\sigma_{\varepsilon,t}^2}
\renewcommand{\top}{\mathsf{T}}
\def\diff{\mathsf{d}}
\def\th{^{\textnormal{th}}}
\def\st{^{\textnormal{st}}}

\def\reals{\bbR}

\definecolor{customorange}{HTML}{D55E00}
\definecolor{customblue}{HTML}{0072B2}

\newgidx{notation}{Notation}
\DTLgidxSetDefaultDB{notation}

\newterm[description={description for A}]{\gDeltakk}

\newcommand{\printnotation}{
    \bgroup
    \edef\locationprefix{}
    \printterms
     [heading={\section*}, 
     condition={\DTLisSubString{\Location}{\locationprefix}},
     sort={},  
     location=first,    
     columns=1  
     ]
    \egroup
    \vskip\baselineskip
    \csuse{@afterheading}
    \csdef{@datagidx@dorerun@warn}{}
}

\makeatletter
\let\orgformatlocation\datagidx@formatlocation
\renewcommand*{\datagidx@formatlocation}[2]{%
  \expandafter\DTLsplitstring\expandafter{#2}{.}{\locprefix}{\locsuffix}%
  \orgformatlocation{#1}{p.\locsuffix}%
}
\makeatother

\dtlsort{Sort}{notation}{\dtlwordindexcompare}

\title{A stable algorithm for smoothness-regularized non-parametric regression}
\author[a,1]{Jiaping Liu}
\author[a]{Daniel J.\ McDonald}

\affil[a]{Department of Statistics, The University of British Columbia}
\date{}

\begin{document}
\maketitle

\begin{abstract}

Smoothing splines are a natural and convenient method for nonparametric
regression. Using the representer theorem, the infinite-dimensional
optimization problem that penalizes smoothness with respect to integrated squared
derivatives, can be reduced to a finite-dimensional problem. Furthermore, the
solution is then computable in closed form by solving a linear system.
Previous work has suggested using a Kalman-filter-type algorithm as an alternative to
the direct solution of the linear system. In this work, we modernize this
approach in a few directions. First, we broaden the class of problems that can
be solved in this way, encompassing additional data structures beyond simple
paths, alternative loss functions beyond squared error, and sparsity-inducing
penalties rather than only squared $L^2$. Second, we demonstrate that the standard
linear system solvers can be highly unstable on these problems, and that our
Kalman filter implementation is much more stable, while still competitive in
terms of speed. Finally, we provide a modern implementation of this algorithm,
wrapping core \texttt{C++} code in user-friendly \texttt{R} functions. We demonstrate the
effectiveness of our approach through synthetic and real-world datasets.

\vspace{10pt}

\end{abstract}

\footnotetext[1]{To whom correspondence should be
  addressed. E-mail: \email{jiaping.liu@stat.ubc.ca}}

\section{Introduction}\label{sec:intro}

Smoothing splines are a well-established technique for non-parametric
regression which closely connect penalized least squares optimization with
a natural notion of smoothness of the estimated function. Suppose that we
observe data $\bfy = (y_1, \ldots, y_n)^\top$ at design points $a < x_1 < x_2 <
\cdots < x_n < b\in \bbR$, with $y_i = f(x_i) + \epsilon_i$ where $\epsilon_i$ is
mutually independent and identically distributed.
For any integer $m \geq 1$, $(2m-1)\th$-degree smoothing spline estimates the function $f$ by solving the variational problem
\begin{equation}
  \minimize_{f}\ \sum_{i=1}^n \big(y_i - f(x_i)\big)^2 + \lambda \int_{a}^{b} \big(f^{(m)}(x)\big)^2\diff x,
\end{equation}
where $f(x)$ is a smooth function of $x$ and $f^{(m)}(x)$ is its
$m\th$ derivative. This criterion trades matching the data with
non-smoothness of $f$ as described by the squared $L^2$-norm of $f^{(m)}$. In
discrete time, the representer theorem \citep[e.g.,][]{wahba1990spline,
green1993nonparametric} shows that the solution can be found by solving the
equivalent finite-dimensional problem
\begin{equation}
    \label{eq:fd-spline}
  \minimize_{\bftheta}\ \sum_{i=1}^n (y_i - \theta(x_i))_2^2 + 
  \lambda \snorm{(K^{(m)})^{1/2}D^{(m)} \bftheta\big}_2^2,
\end{equation}
where $\bftheta\in\bbR^n$, $D^{(m)}$ is the $m\th$-order divided difference
matrix (defined precisely below), $K^{(m)}$ is a particular dense matrix
with a banded inverse \citep{tibshirani2022divided}, and $\snorm{z}_2^2 = \sum
z_i^2$. These problems are equivalent in the sense that the minimizers (when one
exists) satisfy $\hat\theta_i = \hat{f}(x_i)$. The solution is then available in
closed form as
\begin{equation}
\label{eq:spline-solution}
\hat{\bftheta} = \big(I_n + \lambda (D^{(m)})^\top K^{(m)} D^{(m)}\big)^{-1}
\bfy.
\end{equation}
Here, \(G^{(m)}=(D^{(m)})^\top K^{(m)}D^{(m)}\) denotes the
spline penalty matrix, and
\(A^{(m)}=I_n+\lambda G^{(m)}\) denotes the coefficient matrix of the 
corresponding linear system.
In the most common case, where $m=2$ and the design points are
equally spaced, $(D^{(2)} \bftheta)_i = \theta_{i} - 2\theta_{i+1}
+\theta_{i+2}$ is the second-order finite difference of $\bftheta$. 
The banded structure of $D^{(m)}$ facilitates both computational
and space efficiency, and alternative procedures are often used as well.
Continuing, for example, with the special case of $m=2$ and equally spaced design,
the related Bohlmann--Whittaker (BW) problem
\citep{bohlmann1899ein,whittaker1922new,tibshirani2022divided}, obtained by
replacing $K^{(2)}$ with the identity, is equivalent to a linear Gaussian
state-space model with a diffuse prior on the initial state, given by:
\begin{equation}
\label{eq:kf-spline2}
\begin{aligned}
    y_i &= \theta_i + \varepsilon_i, & \varepsilon_i &\sim N(0, \sigma^2), \\
    \theta_{i+1} &= 2\theta_i -\theta_{i-1} + \zeta_i, & \zeta_i &\sim N(0, \tau^2),
\end{aligned}
\end{equation}
where $\sigma^2$ and $\tau^2$ are the observation and transition variances,
respectively, whose ratio is controlled through a single hyperparameter 
$\lambda = \sigma^2 / \tau^2$.
General state-space models have a long history, dating at
least to \citep{kalman1960new,kalman1961new}. An early correspondence between
Bayesian estimation on stochastic processes and smoothing splines was established
by \citet{kimeldorf1970correspondence}, with the improper-prior perspective further
developed by \citet{wahba1978improper}. Various authors
\citep[e.g.][]{weinert1980stochastic,wecker1983signal,
kohn1987new,eubank2003adaptive} have employed the Kalman filter algorithm along
with different backward recursion smoothers for related spline-smoothing
problems.

Our work builds on this literature, extending the Kalman filter approach along
three avenues. First, we allow the loss function to be any closed, proper
convex, twice differentiable function, rather than just the squared error loss.
In particular, this allows us to handle data from single-parameter exponential
families. Second, we allow the structure of the observations to be much more
general than locations $\bfx \in \bbR$. This includes gridded data, data
observed at the leaves of trees, and graphs. Finally, we allow the penalty to be
more general than the squared $\ell_2$-norm, allowing $\ell_1$, $\ell_2$, and
many other choices. We note that, while in principle, our approach enables the
Kalman filter to be used in a wide range of settings, we focus on the cases in
which it is most likely to be computationally advantageous, namely exponential
family losses, path-like data structures, and $\ell_1$- or $\ell_2$-penalties.
Additionally, despite the connection with natural splines described above, we
will focus on pure divided difference regularization.
The techniques
employed to allow these generalizations are optimization-based, relying on
proximal algorithms and the alternating direction method of multipliers
\citep{boyd2011distributed,parikh2014proximal}. Before describing the general
class of problems in detail, we review related work on divided difference
regularization.

\subsection{Related work}
\label{sec:related}

Regularization with divided differences enforces polynomial smoothness over
parameters. The divided difference (or discrete derivative) operator
$D^{(m)}$ has bandwidth $(m+1)$, and is widely used in penalized regression
with least squares or exponential-family losses. The definitive references
on smoothing splines are \citet{wahba1990spline,green1993nonparametric}, but
\citet{tibshirani2022divided} traces the genesis of these methods at least to
\citet{bohlmann1899ein, whittaker1922new}. \citet{tibshirani2022divided}
synthesized the work of Bohlmann and Whittaker in the equally spaced case,
as the estimator
\[
\hat{\bftheta} = \argmin_{\bftheta\in\bbR^n} \sum_{i=1}^n (y_i - \theta_i)^2 +
\lambda \snorm{D^{(m)}\bftheta}_2^2.
\]
This estimator was later
popularized as the Hodrick-Prescott Filter in the econometrics
literature~\citep{HodrickPrescott1981, hodrick1997postwar}. In recent years,
similar techniques that replace $\snorm{D^{(m)}\theta}_2^2$ with
$\snorm{D^{(k+1)}\theta}_1$ for any integer $k>0$ have been employed, often under
the name of trend filtering \citep{steidl2006splines, kim2009ell_1,
tibshirani2014adaptive}. Here, we use $k$ in combination with the $\ell_1$-norm
rather than $m$ with the squared $\ell_2$-norm to emphasize the relation
$(k+1)/2=m$. Optimizing Gaussian loss with the former and $D^{(k+1)}$ leads
to discrete splines of degree $k$; while for odd $k$, $D^{(m)}$ and the latter
lead to splines of degree $k$. For $k=0$, this is a special case of the fused lasso
\citep{tibshirani2005sparsity}, often called total variation denoising
\citep{rudin1992nonlinear}; and if the design points lie along a line, a number
of direct algorithms are available to solve the optimization problem exactly
in linear time \citep{davies2001local, condat2013direct,
johnson2013dynamic, BarberoSra2018}.

Using path-like structures for computational efficiency have been explored in
various contexts. For example, \citet{WangSharpnack2016} and
\citet{KhodadadiMcDonald2019} both examine $\ell_1$-regularized problems on
lines and gridded data, though the first extends their results to general graphs
with Gaussian loss, while the second focuses on lines and grids with loss
function $\ell(\theta_i) = \theta_i + y_i^2 e^{-\theta_i}$.
\Citet{BassettSharpnack2018} considers density estimation on geometric networks,
using a fused lasso penalty. \citet{sadhanala2024exponential} explores
single-parameter exponential family losses with $\ell_1$-penalty on gridded data,  
which provides theoretical guarantees for many of the problems considered here.
Also related, though
much less general, is the work of \citet{Yen02042020}, who examine a related
alternating direction method of multipliers decomposition but focus on the 
specific case of fused lasso.

\paragraph{Notation.}

For positive integers $m$, the notation $[m]$ denotes the set
\smash{$\{1, 2, \dots, m\}$}.
As before, let $\theta_i = \theta(x_i)$ be the parameter of interest at each
design point $x_i$, $i \in [n]$. We allow the design points, $x_i \in
\mathcal{G}$, to be an arbitrary location in a general set $\mathcal{G}$.
In one dimension, define the difference operator $D^{(1)}$ by
\begin{equation}
  (D^{(1)} \theta)_i = \theta_{i+1} - \theta_{i} \text{ for all }
  i\in [m-1], 
\end{equation}
where $\theta \in \reals^m$ and $m>1$. Where necessary, we will use a subscript to
indicate the number of columns of the divided difference operator, e.g.,
$D^{(1)}_m$. The 
$(k+1)\th$-order (forward) divided difference matrix $D^{(k+1)} \in
\reals^{(n-k-1)\times n}$ is defined with the recurrence relation
\begin{equation}
  D^{(k+1)} = D_{n-k}^{(1)} D^{(k)} \text{ for } 0 < k < n-1,
\end{equation}
with appropriate dimensions so that the matrix product makes sense. 

In the case that it is meaningful to consider the distance between observed signals,
e.g., the cost of traversal in time or physical space, corresponding to 
edges of different lengths in the graph, 
it is necessary to adjust the divided difference matrix accordingly:  
\begin{align}
D_{\bfx}^{(k+1)} 
&= D_{n-k}^{(1)} X^k D_{\bfx}^{(k)} 
&\text{with} 
&&X^k =
\diag\Big(k / \textrm{dist}(x_{k+1}, x_1),\ \dots,\ 
k / \textrm{dist}(x_{n}, x_{n-k})\Big), 
\end{align}
where $\textrm{dist}(a, b)$ represents an appropriate distance function 
between data points $a$ and $b$, 
$\bfx$ is also used in the subscripts for indicating the integrated data 
distances, and $X^k$ is a diagonal matrix. 
Similarly, when the observed signals carry different weights,
e.g., due to varying precision or because a node appears in multiple paths
of the graph, it is natural to incorporate a weight vector or a diagonal weight matrix
into the loss. We denote the vector of weights by 
$\bfw = (w_1, \ldots, w_n)^\top$ with $w_i > 0$ for all $i \in [n]$,
and write $\bfW = \diag(\bfw)$ for the corresponding diagonal matrix.

Matrices other than the divided difference operator $D^{(k+1)}$, the specific
diagonal matrix $X^k$, and the identity $I_n$, will be
denoted in uppercase, boldface. Column vectors will be denoted in lowercase
boldface, while a column of a matrix $\bfA$ will be denoted $\bfa_j$.
We will also need the divided difference matrix corresponding to a subset of the
design points. Letting $\bfS_j\in\{0,1\}^{m_j\times n}$ be a selection matrix,
containing exactly one 1 in each row and column, we will occasionally abuse
notation and write $\bfx_j = \bfS_j\bfx$, continuing to use boldface to
distinguish the subset from the $j\th$ element of $\bfx$, $x_j$. In this way, we
write $D_{\bfx_j}^{(k+1)}$ to denote the divided difference matrix corresponding
to an (ordered) subset of $\bfx$. 
Define $\snorm{\cdot}_2$ to be the Euclidean
norm, and denote other $\ell_p$-norms with an appropriate subscript.
Additionally, let $\snorm{\bfa}^2_\bfA = \bfa^\top\bfA\bfa$. When clear,
we will use $f',\ f''$ to denote componentwise first and second derivatives of a
function $f$ respectively. We use $\onevec\{A\}$ as the indicator of the event $A$, taking
the value one if true and zero otherwise.

For the loss function $\ell : \reals^n \rightarrow\reals^n$, we will assume that
it operates componentwise, so that for a vector $\bfa$, $\ell(\bfa) =
(\ell_1(a_1), \ldots, \ell_n(a_n))^\top$. However, we will similarly abuse
notation and write $\ell(\bfS_j^\top \bfa) \in \reals^{n}$ to mean that the
components of  $\ell$ are evaluated precisely at the corresponding entries of
$\bfa$ selected by $\bfS_j$. 

\subsection{The general problem, contributions, and organization}
\label{sec:general-problem}

Our methods can solve a wide range of convex optimization
problems, as long as the objective function can be expressed in the following
general form, for $k>0$
\begin{equation}
\begin{alignedat}{2}
\label{eq:general-obj}
&\minimize_{\bftheta} \ \ \sum_{i=1}^n \ell_i(\theta_i) + 
\sum_{j=1}^J\lambda_j h_j\big(D_{\bfx_j}^{(k)} \bfS_j \bftheta \big).
\end{alignedat}
\end{equation}
We assume that $\bfx$ can be covered by $J$ paths, where each path $j$
contains $m_j$ points, $j=1,\dots,J$, and $\bfS_j$ selects the entries of
$\bftheta$ corresponding to design points on $j$, i.e., $\bfx_j$. 
We also assume that there is a natural ordering of $\bfx_j$. 
It is not necessary for the $J$ paths to be a partition of $\bfx$. 
For example, if $\mathcal{G}$ is a grid graph in 2
dimensions, then each row and column of the grid may correspond to a path.
Another example, which we will return to later, is when $\mathcal{G}$ is a tree,
and each path corresponds to a root-to-leaf path. In each case, $\bfx_j$
and $\bfx_k$, $k\neq j$ may contain some of the same elements. Finally, we
assume that $\ell_i$ is convex and twice differentiable for all $i \in [n]$.

In order to connect \cref{eq:general-obj} with the Kalman Filter (KF), we
exploit two properties of the objective. First, because the penalty decomposes
over paths, the objective is amenable to the consensus form of the alternating
direction method of multipliers (ADMM) optimization
algorithm~\citep{bertsekas1989parallel, nedic2009distributed,
boyd2011distributed}, in which we have at most $J$ copies of the parameter of interest
$\bftheta$, one for each path. Second, because the loss is twice differentiable,
we can use the proximal Newton method to handle the inner optimization. Combining
these two ideas yields a primal problem that resembles \cref{eq:fd-spline} along
each path. 

The main contributions of this manuscript are as follows:
\begin{itemize}
  \item We leverage consensus ADMM combined with proximal Newton to 
  solve a wide range of convex optimization problems with divided difference
  penalties.
  \item We propose a Kalman filter-based algorithm to solve the linear
  system arising from the primal subproblem of ADMM, or directly from
  rewriting the main objective as a quadratic problem.
  \item We establish that the Kalman filter algorithm is more numerically 
  stable than traditional matrix inversion methods while sacrificing little in 
  terms of computational efficiency. It is naturally $O(n)$ for any $k$, and 
  naturally takes advantage of the banded structure of $D^{(k+1)}$.
  This advantage is particularly pronounced in two settings:
  (i) when the design points $\bfx$ are unevenly spaced, so that the divided 
  difference matrix $D_{\bfx}^{(k+1)}$ incorporates distance-dependent scaling 
  via $X^k$; and 
  (ii) when the signals carry heterogeneous weights $\bfw$, incorporated into 
  the loss through $\bfW = \diag(\bfw)$, e.g., due to varying precision or 
  overlapping paths.
  \item We provide empirical results to validate the accuracy and
  computational efficiency of the proposed algorithm in synthetic settings, to
  directly illustrate the advantages of the KF over standard linear system
  approaches.
  \item We demonstrate the utility of the general framework on several real data
  sets with optimization objectives of the form in \cref{eq:general-obj}, including
  gridded satellite data and estimation of the instantaneous reproduction number
  for infectious disease.
\end{itemize}

The remainder of this manuscript is organized as follows. 
\cref{sec:methods} introduces the consensus ADMM decomposition for 
complicated data structures with intersecting paths and the Kalman filter 
for solving the linear systems on individual paths. 
Several examples are included to illustrate the scenarios where the proposed algorithm 
is appropriate to apply.
\cref{sec:exp} presents synthetic experiments to compare the numerical stability 
and computational efficiency of our implementation of the proposed solver with standard 
linear system solvers.
In \cref{sec:data}, we apply our general framework to several real data sets, including 
gridded weather station data for spatial temperature estimation and 
the instantaneous reproduction number estimation for infectious disease. 
\cref{sec:disc} concludes with further discussion on our approach.

\section{Methods}
\label{sec:methods}

In order to motivate the use of the Kalman filter for solving linear systems
arising from pure divided-difference penalties, we first review the consensus
alternating direction method of multipliers (ADMM) algorithm for solving
\cref{eq:general-obj} that gives rise to these systems.

\subsection{The general framework of consensus ADMM on paths}
\label{sec:bg}

While there are many direct solvers for specific forms of \cref{eq:general-obj},
the presence of path structures can be computationally exploited using a
particular choice of consensus ADMM decomposition. For $k>0$ in this context, we
make two substitutions. The first introduces an auxiliary variable to duplicate
the original parameter along each path. The second substitution follows
\citet{ramdas2016fast} and expands $D^{(k+1)} = D^{(1)}_{n-k} D^{(k)}$.
Recall that the definition of the selection matrix $\bfS$ and noting that $\bfS_j^\top\bfS_j$ is a
diagonal matrix with 1's in the entries corresponding to the indices selected by
$\bfS_j$. If $n=5$, for example, and 
$\bfS_j$ selects the second and fourth design points, it yields
$\bfS_j^\top \bfS_j \ell(\bfS_j^\top \bfa) = (0, \ell_2(a_2), 0, \ell_4(a_4), 0)^\top$,
which sets the components whose corresponding nodes are not on path $j$ to be zeros.
We can rewrite \cref{eq:general-obj} equivalently as
\begin{equation} \label{eq:general-obj-rewritten}
  \begin{aligned}
    &\minimize_{\bftheta,\ \calA,\ \calZ} 
    \sum_{j=1}^J \bfw^\top \bfS_j^\top \bfS_j\ell(\bfS^\top_j \bfz_{j}) + 
    \sum_{j=1}^J \lambda_j h_j(D^{(1)}\bfalpha_j)\\
    &\text{subject to } \bfz_j = \bfS_j\bftheta,
    \quad \bfalpha_j = D^{(k)}_{\bfx_j} \bfz_j, 
    \quad j = 1, \ldots, J,
  \end{aligned}
\end{equation}
where $\calA$ refers to the set $\{\bfalpha_1, \ldots, \bfalpha_J\}$, $\calZ =
\{\bfz_1,\dots,\bfz_J\}$, and 
$\bfw^{-1} = \sum_{j=1}^J \bfS_j^\top \onevec$, where each component counts that how
many paths pass through node $i=1,\dots,n$ and $\onevec$ has dynamic dimension $m_j$ for path $j$.
Let $\bfw^{-1}$ be the elementwise inverse of $\bfw$, 
and $\bfW := \diag(\bfw)$ be the diagonal matrix of weights, i.e., the inverse of the
occurrence count of each node, which is fixed for a given graph and path
selection matrix. 
We emphasize that $\calA$ and $\calZ$ are sets rather than matrices because the
dimensions of the component vectors $\bfalpha_j$ and $\bfz_j$ vary with $j$.
Examining the loss term (where it is evaluated componentwise), we see that
$\ell_i$ is evaluated at the $i\th$ entry of $\bftheta$ multiple times if $x_i$
is included in multiple paths. To avoid multiple counting, the weights $w_i$
compensate. By duplicating $\bftheta$, the optimization now partially decouples
across paths. The scaled augmented Lagrangian of the objective in \cref{eq:general-obj-rewritten} is
\begin{align}
  \calL(\bftheta, \calA, \calZ, \bfu, \bfv) &= 
  \sum_{j=1}^J \left[ \bfw^\top \bfS_j^\top\bfS_j \ell(\bfS^\top_j \bfz_{j}) + 
  \lambda_j   h_j(D^{(1)} \bfalpha_j)
  + \frac{\rho_j}{2}\snorm{\bfalpha_j - D^{(k)}_{\bfx_j}\bfz_j + \bfu_j}_2^2 - \frac{\rho_j}{2}\snorm{\bfu_j}_2^2\right. \\
   &\quad \left. +
   \frac{\gamma_j}{2}\snorm{\bfz_j - \bfS_j\bftheta + \bfv_j}_2^2 - \frac{\gamma_j}{2}\snorm{\bfv_j}_2^2\right],
\end{align}
given $\bfw, \bfS_j, \lambda_j, \rho_j, \gamma_j, D^{(k)}_{\bfx_j}, D^{(1)}, j\in[n]$. 
After some simplification, the ADMM update steps for  minimizing $\calL_{\rho}(\bftheta, \calA, \calZ,
\bfu, \bfv)$ are then given by 
\begin{subequations}
\label{eq:admm-consensus}
\begin{align}
\label{eq:admm-quadratic}
\bfz_j^{+} &\leftarrow \Argmin{\bfz_j} 
\bfw^\top \bfS_j^\top\bfS_j \ell(\bfS_j^\top\bfz_j) 
+ \frac{\gamma}{2}\snorm{\bfz_j - \bfS_j\bftheta  + \bfv_j}_2^2
+ \frac{\rho}{2}\snorm{D_{\bfx_j}^{(k)}\bfz_j - (\bfalpha_j + \bfu_j)}_2^2, 
\quad j = 1, \ldots, J,\\
\label{eq:admm-penalty}
\bfalpha_j^{+} &\leftarrow \Argmin{\bfalpha_j} 
\lambda_j h_j(D^{(1)}\bfalpha_j) +  
\frac{\rho}{2}\snorm{D_{\bfx_j}^{(k)}\bfz_j^{+} - (\bfalpha_j + \bfu_j)}_2^2, 
\quad j = 1, \ldots, J,\\
\label{eq:admm-dual-u}
\bfu_j^{+} &\leftarrow \bfu_j + \bfalpha_j^{+} - D^{(k)}_{\bfx_j}\bfz_j^{+},
\quad j = 1, \ldots, J,\\
\label{eq:admm-consensus-theta}
\bftheta^{+} &\leftarrow \bfW
\sum_{j=1}^J \bfS_j^\top (\bfz_j^{+} + \bfv_j), \\
\label{eq:admm-dual-vv} 
\bfv_j^{+} &\leftarrow \bfv_j + \bfz_j^{+} - \bfS_j\bftheta^{+},
\quad j = 1, \ldots, J.
\end{align}
\end{subequations}

This sequence of updates has a number of appealing features. First, other than
the $\bftheta$-step, which is simply a weighted mean, all updates decouple
across paths and can be computed in parallel. Second, the $\bfz$ step involves
the componentwise loss function $\ell$, a componentwise quadratic term, and a
quadratic term involving $D_{\bfx_j}^{(k)}$. This is the update to which we will
apply the Kalman filter in the next section. Third, the $\bfalpha$ step
involves only the proximal operator of $h_j$ (composed with $D^{(1)}$) and a
quadratic term, which is straightforward to compute for many choices of $h_j$.
Finally, the dual updates for $\bfu$ and $\bfv$ are simple vector additions.
The detailed derivations of these updates will be provided in the Appendix \ref{sec:admm-deriv}.
We will close this section by illustrating the above framework on a few
different scenarios, including objectives with $\ell_1$ norm or non-Gaussian loss, 
data structure such as trees, uneven weights on data points, or 
unequal lengths of edges.

\begin{example}
  \label{ex:trend-filtering}
Consider the example of trend filtering \citep{tibshirani2014adaptive}, which
combines Gaussian loss with a penalty using the $\ell_1$-norm of the
$(k+1)\st$-order divided difference of the parameter:
\begin{equation}\label{eq:tf}
\htheta = \Argmin{\bftheta} \fr{2} \snorm{\bfy - \bftheta}_2^2 
+ \lambda \snorm{\Dkk_{\bfx}\bftheta}_1. 
\end{equation}
This clearly has the form of \cref{eq:general-obj} with $J=1$, $\ell_i(\theta_i)
= (y_i - \theta_i)^2 / 2$, and $h_1(\cdot) = \snorm{\cdot}_1$. This optimization
problem may be solved using a variety of algorithms such as the primal-dual
interior point algorithm proposed in \citep{kim2009ell_1} or using a general
purpose convex solver such as \texttt{CVXR} \citep{cvxr2020}. Because $J=1$,
there is no need to introduce auxiliary variables to duplicate $\bftheta$, and
we can avoid the $\bftheta$ and $\bfv$ steps in 
\cref{eq:admm-consensus-theta,eq:admm-dual-vv}. 
Therefore, we have $w_i = 1$ and $\bfS^\top\bfz =
\bfS^\top\bfS\bftheta=\bftheta$. The result is exactly the ADMM algorithm proposed by
\citet{ramdas2016fast}. In particular, \cref{eq:admm-quadratic}, rewritten in the single
variable $\bftheta$, becomes
\begin{equation}
  \label{eq:tfex-theta-step}
  \bftheta^{+} \leftarrow \Argmin{\bftheta}
  \frac{1}{2}\sum_{i=1}^n (y_i - \theta_i)^2 + 
  \frac{\rho}{2}\sum_{i = k+1}^n 
  \Big(\alpha_i - (\Dk_{\bfx}\bftheta)_i + u_i\Big)^2.
\end{equation}
This is easily seen to be an unconstrained quadratic program with the closed
form solution
\begin{equation}
  \Big(I_n + \rho (\Dk_\bfx)^\top \Dk_\bfx\Big)^{-1}
  \Big(\bfy + \rho (\Dk_\bfx)^\top(\bfalpha + \bfu)\Big).
\end{equation}
However, \cref{eq:tfex-theta-step} is also equivalent to a linear Gaussian
state-space model, and therefore, it may be solved using
the Kalman filter, as we will demonstrate in the next section.
\end{example}

\begin{example}
  \label{ex:rtestim}
The instantaneous reproduction number, $R_t$, is a key
quantity for understanding infectious disease dynamics. This quantity relates the
number of secondary infections at time $t$ relative to all preceding primary
infections, and values larger than 1 indicate epidemic growth, while values less
than 1 indicate decline. While a number of statistical methods exist for
estimating $R_t$ from incidence data
\citep{cori2013new,abbott2020estimating,parag2021improved}, the method of
\citet{liu2024rtestim} uses a Poisson loss with smoothness penalty that fits
into the framework of \cref{eq:general-obj}. Specifically, given infection
counts $\bfy$, the estimator $\hat{R}$ is defined as
\begin{equation}
  \hat{R} = \Argmin{\bftheta} \sum_{i=1}^n \eta_i \exp(\theta_i) - y_i \theta_i
  + \lambda \snorm{D^{(k+1)} \bftheta}_1,
\end{equation}
where total infectiousness $\bfeta = \bfg * \bfy$ for a given delay
distribution $\bfg$, and $*$ denotes convolution. Similar to the trend filtering
example, this has $J=1$, $\ell_i(\theta_i) = \eta_i \exp(\theta_i) - y_i
\theta_i$, and $h_1(\cdot) = \snorm{\cdot}_1$. Unlike the previous example,
the loss function is not quadratic, so \cref{eq:admm-quadratic} rewritten
in the single variable $\bftheta$, becomes
\begin{equation}
  \label{eq:rtestim-theta-step}
  \bftheta^{+} \leftarrow \Argmin{\bftheta}
  \sum_{i=1}^n \eta_i \exp(\theta_i) - y_i \theta_i
  + \frac{\rho}{2}\sum_{i = k+1}^n 
  \Big((\Dk_{\bfx}\bftheta)_i - \alpha_i + u_i\Big)^2.
\end{equation}
Proximal Newton method can then be applied to solve a second-order approximate 
method of the non-quadratic loss iteratively to compute the optimizer, which 
results in a subproblem for which the proposed Kalman filter algorithm is a 
competitive solver.
\end{example}

\begin{figure}[tb] 
  \centering
  \begin{tikzpicture}[level distance=1cm, sibling distance=1.5cm,every node/.style={circle, draw, minimum size=0.8cm, inner sep=0pt}]
  
    \node {1}
      child {node {2} 
        child {node {3}}
        child [missing]
      }
      child {node {4}
        child {node {5}}
        child {node {6}}
      };
  
    \begin{scope}[xshift=5cm]
      \node (root1) at (0,0) {1}
        child {node {2}
          child {node {3}}
          child [missing]
        }
        child [missing];
      \node[dashed] (root2) at (2,0) {1}
        child [missing]
        child {node (child41) {4} 
          child {node {5}}
          child [missing]
        };
      \node[dashed] (root3) at (4,0) {1}
        child [missing]
        child {node[dashed] (child42) {4} 
          child [missing]
          child {node {6}}
        };
      \draw[dashed] (root1) -- (root2);
      \draw[dashed] (root2) -- (root3);
      \draw[dashed] (child41) -- (child42);
    \end{scope}
  \end{tikzpicture}
  \caption{An example tree \textit{(left)} and its decomposition into paths \textit{(right)}.} \label{fig:toy-tree}
\end{figure}
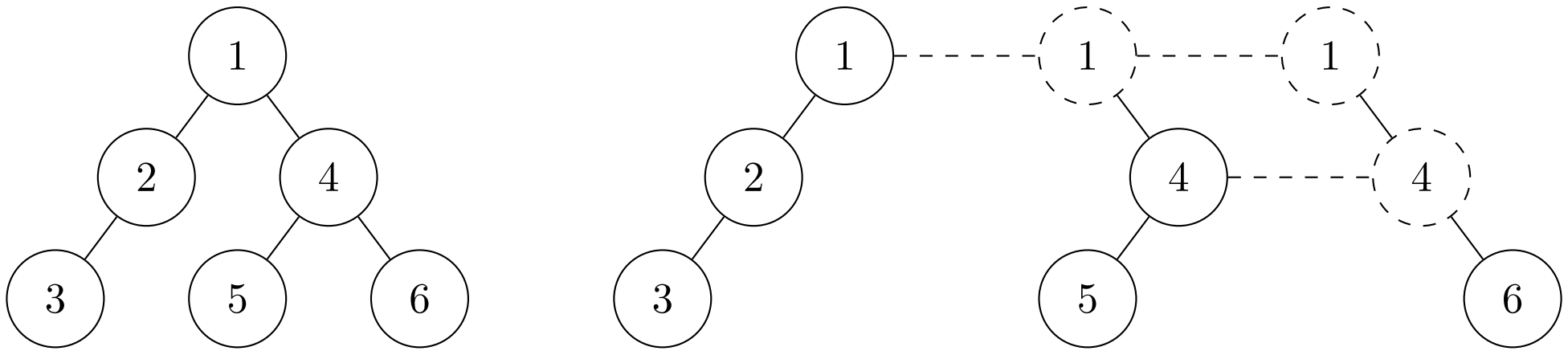

\begin{example}
  \label{ex:tree-laplacian}
\Cref{fig:toy-tree} shows a small example of the sort of decomposition along
paths envisioned by our methods. 
Given an observed signal vector $\bfy$ on the nodes of a tree,
corrupted with Gaussian noise, the first-order Laplacian smoothing problem
\citep{smola2003kernels,WangSharpnack2016} can be defined as:
\begin{equation}
  \begin{split}
    \htheta := \Argmin{\bftheta} \fr{2n} \norm{\bfy - \bftheta}_2^2 + \lambda \bftheta^\top \bfL \bftheta,
  \end{split}
\end{equation}
where $\bftheta^\top \bfL \bftheta = \sum_{i\sim j} (\theta_i - \theta_j)^2$
for adjacent nodes $i,j$ in the tree.
That is, $\bfL$ is the graph Laplacian matrix of the tree, and the sum is over
neighbors in the tree. In contrast to \cref{ex:trend-filtering}, because the
penalty involves only first differences, we can avoid introducing the auxiliary
variable $\calA$ and the $\bfa$ and $\bfu$ steps in
\cref{eq:admm-penalty,eq:admm-dual-u}. The scaled augmented Lagrangian then reduces to
\begin{equation}
  \begin{split}
    \calL_{\lambda,\rho}(\bftheta,\calZ,\bfv) 
    = \frac{1}{2n}\sum_{j=1}^J \bfw^\top \bfS_j^\top \ell(\bfS_j^\top \bfz_j) 
    + \frac{\lambda}{2} \sum_{j=1}^J \snorm{\Dun \bfz_j}_2^2 
    + \frac{\gamma}{2} \sum_{j=1}^J \snorm{\bfz_j - \bfS_j\bftheta + \bfv_j}_2^2 - \frac{\gamma}{2} \sum_{j=1}^J \snorm{\bfv_j}_2^2,
  \end{split}
\end{equation}
where $J$ is the number of paths in the tree decomposition ($J=3$ in
\cref{fig:toy-tree}). The $\bfz$ step in \cref{eq:admm-quadratic}, after
some simplification, can be written as
\begin{equation}
  \label{eq:treeex-theta-step}
  \bfz_j^{+} \leftarrow 
  \Argmin{\bfz_j}
  \frac{1}{n}\sum_{k=1}^{m_j}\widetilde w_{j,k}(\widetilde y_k - z_{j,k})^2
  + \lambda \sum_{k = 2}^{m_j}(\Dun \bfz_j)^2_k +
   \gamma\sum_{k = 1}^{m_j}\big(z_{j,k} - (\bfS_j\bftheta)_k + v_{j,k}\big)^2,
\end{equation}  
where $\widetilde\bfw_{j} = \diag(\bfS_j{\bfw^{\frac{1}{2}}}(\bfS_j{\bfw^{\frac{1}{2}}})^\top) = \{\widetilde w_{j,k}\}_{k=1}^{m_j}$ 
are the weights for nodes on path $j$, $\widetilde\bfy = \bfS_j\bfy=\{y_k\}_{k=1}^{m_j}$, and $\bfz_j=\{z_{j,k}\}_{k=1}^{m_j}$, 
where $\bfw^{\frac{1}{2}}$ is the elementwise square root of $\bfw$.
\end{example}

\begin{example}
  \label{ex:weighted-spline}
Weighted smoothing splines
\citep{wahba1990spline,green1993nonparametric} arise when
heteroscedastic observations or replicated measurements yield known
precision weights $w_i > 0$. In finite-dimensional form, these weights enter the
data-fidelity term in the following objective:
\begin{equation}\label{eq:weighted-spline}
\htheta = \Argmin{\bftheta} \fr{2}\sum_{i=1}^n w_i(y_i - \theta_i)^2
+ \lambda \snorm{(K^{(m)})^{1/2}D^{(m)}_{\bfx}\bftheta}_2^2.
\end{equation}
This has the form of \cref{eq:general-obj} with $J=1$, $k=m$,
$\ell_i(\theta_i) = w_i(y_i - \theta_i)^2 / 2$, and
$h_1(\bfa) = \snorm{(K^{(m)})^{1/2}\bfa}_2^2$.
Replacing $K^{(m)}$ by the identity yields the related BW-type objective with
observation weights in the data-fidelity term:
\begin{equation}\label{eq:weighted-bw}
\htheta_{\mathrm{BW}} = \Argmin{\bftheta} \fr{2}\sum_{i=1}^n
w_i(y_i - \theta_i)^2
+ \lambda \snorm{D^{(m)}_{\bfx}\bftheta}_2^2.
\end{equation}
Unlike \cref{ex:trend-filtering,ex:rtestim,ex:tree-laplacian}, where the weights are either
trivial or introduced by the proximal Newton linearization, here the weight
matrix $\widetilde{\bfW} = \diag(w_1,\ldots,w_n)$ comes directly from the
data-generating process.
Because both the loss and the penalty are quadratic, the minimizer is obtained
by solving a linear system.
For the BW-type problem in \cref{eq:weighted-bw}, the KF solver applies
straightforwardly.
\end{example}

\begin{remark}
  There are often multiple ways to decompose a problem like
  \cref{eq:general-obj} into paths or updates. For example, in
  \cref{fig:toy-tree}, we could have chosen to decompose the tree into the two
  paths (3,2,1,4,6) and (5,4). Similarly, it is not necessarily advantageous to
  decompose $\Dkk = \Dun\Dk$, and \cref{ex:tree-laplacian} does not. Different
  decompositions will lead to different sequences of updates in
  \cref{eq:admm-consensus} and hence different computational efficiency.
  Especially useful are those decompositions that ``orthogonalize''
  \cref{eq:admm-quadratic,eq:admm-penalty} as well as those that lead to
  ``simple'' (e.g., closed-form or $O(n)$) updates in \cref{eq:admm-penalty}.
  Investigations of decompositions for specific problems have appeared
  frequently in the literature, but are complementary to our focus on solving the
  linear systems that arise.
\end{remark}

In each of \cref{ex:trend-filtering,ex:rtestim,ex:tree-laplacian}, one of
the updates is given by the solution to a linear system involving a difference
matrix plus a diagonal, along with a mean adjustment. In the next section, we
show how these linear systems may be solved efficiently using the Kalman filter.

\subsection{The Kalman filter and linear systems of divided differences}
\label{sec:algo}

The class of applicable linear-system solvers can be narrowed according to 
the algebraic structure of the systems considered here, including those arising from 
\cref{eq:tfex-theta-step,eq:treeex-theta-step,eq:weighted-bw}.
The coefficient matrix is sparse, symmetric positive definite, and banded, 
making direct factorizations that utilize these properties the most natural candidates. 
A sparse Cholesky-type factorization most directly exploits this structure, 
using symmetry and positive definiteness while benefiting from the narrow 
sparsity pattern \citep{davis2006direct}. 
A sparse QR factorization decomposes the coefficient matrix into an orthogonal 
factor $Q$ and an upper-triangular factor $R$, and provides an alternative direct 
approach. It exploits sparsity without requiring symmetry or positive definiteness 
and is therefore less susceptible to factorization breakdown caused by a loss of 
numerical positive definiteness, although it generally requires greater computation 
and storage for the same sparsity pattern \citep{davis2011spqr,golub2013matrix}.
A general sparse factorization into lower- and upper-triangular factors 
is also applicable, but it treats the coefficient matrix as nonsymmetric and 
therefore does not use its full structure \citep{davis2006direct}. 
Iterative methods introduce condition-dependent convergence, preconditioning, 
and stopping-rule effects \citep{golub2013matrix}. 
We therefore focus on sparse Cholesky and sparse QR as representative 
structure-exploiting and general sparse direct methods, respectively.

Both approaches, however, operate directly on the coefficient matrix 
and therefore remain exposed to its underlying conditioning. 
When the input locations are highly uneven, the divided-difference coefficients 
can differ by many orders of magnitude, and forming the penalty matrix can further
amplify this scale disparity through squared singular values 
\citep{golub2013matrix}. 
Consequently, a computed solution can have a small residual, meaning that it 
nearly satisfies the linear system in \cref{eq:general-kf-quadratic-sol}, yet 
have a large forward error, meaning that it differs substantially from the exact 
solution \citep{higham2002accuracy}. 
This limitation motivates the proposed Kalman formulation, which exploits the 
path structure through a low-dimensional state representation and avoids 
explicitly constructing the penalty matrix.

The following state-space construction shows how the same systems in
\cref{eq:tfex-theta-step,eq:treeex-theta-step} can be solved
through sequential operations on state and covariance matrices whose dimension
is determined by the divided-difference order rather than by the dimension of
the full coefficient matrix.

\subsubsection{The state-space model}
\label{sec:method-simple}

Each of the optimization problems given in
\cref{eq:admm-quadratic,eq:tfex-theta-step,eq:treeex-theta-step}
has the general form
\begin{equation}
  \label{eq:general-kf-quadratic}
  \Argmin{\widetilde\bftheta} \snorm{\widetilde\bfy - \widetilde\bftheta}_{\widetilde{\bfW}}^2 + 
  \lambda\snorm{\Dk_\bfx \widetilde\bftheta - \widetilde\bfc}_2^2,
\end{equation}
for $k\geq 1$, and appropriate choices of $\widetilde\bfy$,
$\widetilde\bftheta$, $\widetilde{\bfW}$, $\lambda$, $\widetilde\bfc$.
Here, $\widetilde\bfc$ serves as a mean adjustment: when $\widetilde\bfc \neq \mathbf{0}$,
the penalty encourages $\Dk_\bfx \widetilde\bftheta$ to be close to 
$\widetilde\bfc$ rather than zero, shifting the implied mean structure 
of the state-space model accordingly.
We use tildes throughout this subsection to distinguish these notations from
the corresponding notations in the original objective \cref{eq:general-obj}:
in the ADMM setting, \cref{eq:general-kf-quadratic} is a quadratic subproblem
(e.g., the $\bfz$-update in \cref{eq:admm-quadratic}), not the original estimation
problem itself. 
Furthermore, the minimizer of \cref{eq:general-kf-quadratic} is given by the 
solution of the linear system
\begin{equation}
\label{eq:general-kf-quadratic-sol}
\Big(\widetilde{\bfW} + \lambda (\Dk_\bfx)^\top \Dk_\bfx \Big)\widetilde\bftheta 
= \widetilde{\bfW} \widetilde{\bfy} + \lambda (\Dk_\bfx)^\top \widetilde\bfc.
\end{equation}
We will illustrate these choices specifically by revisiting
\cref{ex:trend-filtering,ex:rtestim} below. 

To solve the linear system in \cref{eq:general-kf-quadratic} using the
Kalman filter, we first construct a linear state-space model such that the mean
of its state process is equivalent to the minimizer of
the linear system. For each index $t>k$, such a state-space model
is given by 
\begin{equation} 
  \begin{aligned}
    \label{eq:original-state-model}
    g_{t} \bfvt_{t} &= \widetilde\bfM_{t-1} \bfvt_{t-1} + \widetilde\bfc_{t-1} + \bfe_1\widetilde\eta_{t-1},&\widetilde\eta_{t-1} &\sim N(0, \sigma^2_{\tilde{\eta},t-1}) \\
    \widetilde y_{t} &= \bfe_1^{\top} \bfvt_{t} + \varepsilon_{t}, &\varepsilon_{t} 
    &\sim N(0, \resvart),
  \end{aligned}
\end{equation}
where $\bfe_1 = (1, 0,\cdots, 0)^{\top}$, 
$\widetilde\bfc_{t-1} \in \reals^k$ is the mean adjustment subvector 
corresponding to state $\bfvt_{t-1}$, derived from the relevant entries 
of $\widetilde\bfc$, and the state and
observation noise $\widetilde\eta_t$ and $\varepsilon_t$ are mutually and serially
independent. For the general form in \cref{eq:general-kf-quadratic}, the state
vector at time $t>0$ is defined as $\bfvt_t = (\theta_t, \dots,
\theta_{t-k-1})^{\top}$ and the transition matrix
$\widetilde\bfM_{t-1}\in\reals^{k\times k}$ for $t>k$
is
\begin{equation}
  \widetilde\bfM_{t-1} = \left(
  \begin{array}{*{4}{c}}
    -(\Dk_{\bfx})_{t-k,t-1} & -(\Dk_{\bfx})_{t-k,t-2} & \cdots & -(\Dk_{\bfx})_{t-k,t-k} \\
    & & & 0 \\
    & & & 0 \\
    \multicolumn{3}{c}{\raisebox{\dimexpr\normalbaselineskip+.7\ht\strutbox-.5\height}[0pt][0pt]
        {\scalebox{1.5}{$I_{k-1}$}}
        } & \vdots\\
    & & & 0 
  \end{array}
  \right).
\end{equation}
Finally, observe that $g_t =
(\Dk_{\bfx})_{t-k,t}$. To render this transition equation amenable to
inference, we divide through by this scalar, resulting in the rescaled model 
\begin{equation} 
  \begin{aligned}
    \label{eq:scaled-state-model}
    \bfvt_{t} &= \bfM_{t} \bfvt_{t-1} + \bfc_{t} + \bfe_1\eta_{t},&\eta_{t} &\sim N(0, \sigma^2_{\eta,t}) \\
    \widetilde y_{t} &= \bfe_1^{\top} \bfvt_{t} + \varepsilon_{t}, &\varepsilon_{t} 
    &\sim N(0, \resvart),
  \end{aligned}
\end{equation}
where $\bfM_{t}=\widetilde\bfM_{t-1}/g_t$ is the scaled transition matrix, 
$\bfc_{t} = \widetilde\bfc_{t-1}/g_{t}$ is the scaled mean adjustment vector, and
$\eta_{t}= \widetilde\eta_{t-1}/g_t $ is the transition noise with variance
$\sigma^2_{\eta,t} =  \sigma^2_{\tilde\eta, t-1} / g_{t}^2$. The scaled transition
matrix from states $\bfvt_{t-1}$ to $\bfvt_t$ is 
\begin{equation}
  \bfM_{t} = \left(
  \begin{array}{*{4}{c}}
    -(\Dk_{\bfx})_{t-k,t-1}/g_t & -(\Dk_{\bfx})_{t-k,t-2}/g_t & \cdots & -(\Dk_{\bfx})_{t-k,t-k}/g_t \\
    & & & 0 \\
    & & & 0 \\
    \multicolumn{3}{c}{\raisebox{\dimexpr\normalbaselineskip+.7\ht\strutbox-.5\height}[0pt][0pt]
        {\scalebox{1.5}{$I_{k-1}$}}
        } & \vdots\\
    & & & 0 
  \end{array}
  \right).
\end{equation}

\begin{remark}
In simple cases, when the locations $\bfx$ are evenly spaced, because $\Dkk$ has
same nonzero band per row, the same scale and transition matrices are used for
each time point $t\geq 1$. Thus, the state-space model in
\cref{eq:scaled-state-model} has time-invariant $\bfM = \bfM_t$ and $\eta_t$
will be i.i.d.
\end{remark}

\setcounter{example}{0}
\begin{example}[continued]
The trend filter in
\cref{eq:tfex-theta-step} is easily written as a state-space model. Taking, for concreteness, the 
case of evenly-spaced $\bfx$ and $k=2$, we have
\begin{equation} 
  \begin{aligned}
    \begin{pmatrix} \theta_t\\ \theta_{t-1} \end{pmatrix}
    &= \begin{pmatrix}2 & -1\\1 & 0\end{pmatrix} 
    \begin{pmatrix} \theta_{t-1}\\ \theta_{t-2} \end{pmatrix} 
    + \begin{pmatrix}\alpha_{t-1}-u_{t-1}\\\alpha_{t-2} - u_{t-2}\end{pmatrix} + 
    \bfe_1\eta_{t-1}, &\eta_{t-1} &\sim N(0, 1) \\
    y_{t} &= 
    \bfe_1^{\top} \begin{pmatrix} \theta_t\\ \theta_{t-1} \end{pmatrix} 
    + \varepsilon_{t}, &\varepsilon_{t} 
    &\sim N(0, n\rho).
  \end{aligned}
\end{equation}
\end{example}

\begin{example}[continued]
The optimization in \cref{eq:rtestim-theta-step} is less straightforward due to
the exponential family loss. However, the standard approach to solving such
problems is proximal Newton which is equivalent to Fisher scoring, here. Writing
out the Newton step leads to a weighted least squares approximation
(up to a constant, see Appendix for details) of the likelihood
$\ell_i(\theta_i) \approx w_i (\theta_i - \widetilde{y}_i)^2,$
where $w_i = \eta_i \exp(\theta^{-}_i)$ and $\widetilde{y}_i = \theta^{-}_i - 1 + y_i/(\eta_i \exp(\theta^{-}_i))$, with $\theta^{-}_i$ being the current
iterate. Therefore, for evenly spaced $\bfx$ and $k=3$, the state-space model
for the Newton step is
\begin{equation}
  \begin{aligned}
    \begin{pmatrix} \theta_t\\ \theta_{t-1}\\ \theta_{t-2} \end{pmatrix}
    &= \begin{pmatrix}
      3 & -3 & 1\\
      1 & 0 & 0\\
      0 & 1 & 0
    \end{pmatrix} 
    \begin{pmatrix} \theta_{t-1}\\ \theta_{t-2}\\ \theta_{t-3} \end{pmatrix} 
    + \begin{pmatrix} \alpha_{t-1} - u_{t-1}\\ \alpha_{t-2} - u_{t-2}\\ 
      \alpha_{t-3} - u_{t-3}\end{pmatrix} + 
    \bfe_1\eta_{t-1}, &\eta_{t-1} &\sim N(0, 1) \\
    \widetilde y_{t} &= 
    \bfe_1^{\top} \begin{pmatrix} \theta_t\\ \theta_{t-1}\\ \theta_{t-2} \end{pmatrix} 
    + \varepsilon_{t}, &\varepsilon_{t} 
    &\sim N(0, \rho/w_t).
  \end{aligned}
\end{equation}
\end{example}

\subsubsection{The Kalman filter and backward smoothing}
\label{sec:kf-smoother}

We now describe the Kalman filter algorithm \citep{kalman1961new}, backward
smoothing algorithm, and initialization for solving the scaled state-space model
in \cref{eq:scaled-state-model}. The Kalman filter algorithm recursively updates
the posterior distribution of the hidden states $\bfvt_t$, using
the observation $\widetilde{y_t}$, where both the prior and the likelihood
distributions are Gaussian, leading to a Gaussian posterior due to conjugacy. As
such, the Kalman filter performs sequential updates of the mean and variance of
the hidden states. Because all distributions involved are Gaussian, the
posterior mean of the states coincides with the mode, which is the optimal
solution to the linear system in \cref{eq:general-kf-quadratic}.

Denote the posterior mean of the state vector at time $t$ given observed signals
up until time $j\leq t$ by $\widetilde\bfvt_{t\vert j},$ $t,j= 0,\dots, n$
with $\widetilde\bfvt_{0\vert 0}$ being a prior mean based on no
observations, and the corresponding variance-covariance matrix as $\bfP_{t\vert
j}$. The (forward) Kalman filter iterates two steps recursively: prediction and
update. The first predicts the distribution of $\bfvt_{t}$, 
$N(\widetilde\bfvt_{t\vert t-1}, \bfP_{t\vert t-1})$, using the state
transition and the mean $\widetilde\bfvt_{t-1\vert t-1}$ and variance
$\bfP_{t-1\vert t-1}$ of the previous iterate,
while the second updates that predictive distribution to 
$N(\widetilde\bfvt_{t\vert t}, \bfP_{t\vert t})$ by incorporating the new
observation $\widetilde y_t$.
Upon reaching the final observation, the filter is followed by backward
smoothing, incorporating future observations to produce estimates
$\hat\bfvt_t$ of $\bfvt_t$ that depend on all available observations.

The standard filtering and smoothing steps track both the mean and variance, but
because we are interested only in the mode conditional on all data, we can
simplify some computations during the smoothing iterations. To this end, we
apply the modified Bryson-Frazier (MBF) smoother \citep{bierman1973fixed} with
the single time-step smoother cross-covariance matrices developed by \citet{martin2013modified}.
Standard smoothing algorithms, e.g., the Rauch-Tung-Striebel smoother, require
storing and inverting all the state covariances during filtering. The MBF
smoother is more efficient for our purposes, where only (first element of) the
mode $\hat\bfvt_t$ is necessary. 

The procedure described so far only applies for $t>k$. To initialize the
algorithm, while ensuring that the smoothed mean matches the solution to the
quadratic program, requires diffuse initialization. 
This is typically used when there
is no prior information about the initial states. 
Following the notation of \citet{DurbinKoopman2001}, and defining the
non-informative prior as $\bfvt_1 \sim N(0,\inf I)$, reexpress the prior variance
as a sum of two components, a diffuse part and a proper part, such that 
$\bfP_{0} = \kappa \bfP^{\infty}_{0} + \bfP^{\ast}_{0}$
where $\kappa \to\infty$, $\bfP^{\infty}_0 = I_{k}$, and
$\bfP^{\ast}_0 = 0$. 
Diffuse initialization then performs the same recursion as the regular Kalman
filter, with the difference being that all other updates are similarly separated.
A similar correction is required during the backward smoothing iteration, when
$t\leq k$. 

Pseudo-code of the entire algorithm for solving the sparse linear system in
\cref{eq:admm-quadratic}, or equivalently the state-space model in
\cref{eq:scaled-state-model}, is given in \cref{alg:kf-algo}. 
Detailed derivation of the algorithms of forward filter, backward smoothing, and
the diffuse and smoothing of initial states are deferred to
\cref{sec:append-lemma}, and algorithms are deferred to \cref{sec:linsys-algo}. 

\begin{algorithm2e}[tb]
\DontPrintSemicolon
\SetAlgoLined
\caption[Diffuse KFS]{Diffuse Kalman filter--smoother (KFS) with
  diffuse initialization and MBF backward smoothing for the
  pathwise quadratic in~\cref{eq:general-kf-quadratic}.}
\label{alg:kf-algo}
\KwIn{$n,k$; $\widetilde{\bfy}$; coefficients $\bfM_{t-1},\bfc_{t-1},
  \sigma_{\eta,t-1}^2,\resvart$ as in~\cref{eq:scaled-state-model};
  diffuse initialization for $t\le k$.}
\KwOut{$\hat{\theta}_t=\bfe_1^{\top}\hat{\bfvt}_{t|n}$, $t=1,\ldots,n$
  (minimizer of~\cref{eq:general-kf-quadratic}).}
\BlankLine
\cref{alg:initial-diffuse}\tcp*{diffuse initialization}
\BlankLine
\For(\tcp*[f]{Kalman filter}){$t = k+1$ \KwTo $n$}{
  $\widetilde{\bfvt}_{t|t-1} \leftarrow \bfM_{t}\widetilde{\bfvt}_{t-1|t-1}+\bfc_{t}$\;
  $P_{t|t-1} \leftarrow \bfM_{t}P_{t-1|t-1}\bfM_{t}^{\top}
    + \sigma_{\eta,t}^2\,\bfe_1\bfe_1^{\top}$\;
  $\nu_t \leftarrow \widetilde{y}_t-\bfe_1^{\top}\widetilde{\bfvt}_{t|t-1}$\;
  $\sigma^2_{\nu,t} \leftarrow \bfe_1^{\top}P_{t|t-1}\bfe_1 + \resvart$\;
  $\bfk_t \leftarrow (\sigma^2_{\nu,t})^{-1}P_{t|t-1}\bfe_1$\;
  $\widetilde{\bfvt}_{t|t} \leftarrow \widetilde{\bfvt}_{t|t-1}+\bfk_t \nu_t$\;
  $P_{t|t} \leftarrow P_{t|t-1}-\bfk_t \sigma^2_{\nu,t}\bfk_t^{\top}$\;
}
\BlankLine
$\boldsymbol{\xi}_n\leftarrow \mathbf{0}$\; $t\leftarrow n$\;
\While(\tcp*[f]{MBF smoothing}){$t\ge k+1$}{
  $\hat{\bfvt}_{t|n} \leftarrow \widetilde{\bfvt}_{t|t}-P_{t|t}\boldsymbol{\xi}_t$\;
  $\boldsymbol{\zeta}_t \leftarrow -(\nu_t/\sigma^2_{\nu,t})\,\bfe_1
    + (I_k-\bfk_t\bfe_1^{\top})^{\top}\boldsymbol{\xi}_t$\;
  $\boldsymbol{\xi}_{t-1} \leftarrow \bfM_{t-1}^{\top}\boldsymbol{\zeta}_t$\;
  $t\leftarrow t-1$\;
}
\BlankLine
\cref{alg:initial-smooth}\tcp*{diffuse initial-state smoothing}
\KwRet{$\{\bfe_1^{\top}\hat{\bfvt}_{t|n}\}_{t=1}^{n}$}
\end{algorithm2e}

Finally, we establish the equivalence between the state-space model in
\cref{eq:scaled-state-model} and the penalized least-squares problem in
\cref{eq:general-kf-quadratic}.

\begin{proposition}[Posterior mean equals the penalized least-squares solution]
\label{prop:equiv}
Under the model in~\cref{eq:scaled-state-model} with diffuse initialization
$\bfvt_1 \sim N(\mathbf{0},\, \kappa I)$,
$\kappa \to \infty$,
as in \citep[Chap.~5]{DurbinKoopman2001}, the stacked posterior
expectation
$\{\bbE(\theta_t \mid \widetilde{y}_{1:n})\}_{t=1}^{n}$
coincides with the unique minimizer
of~\cref{eq:general-kf-quadratic}, characterized by \cref{eq:general-kf-quadratic-sol}.
\end{proposition}
\begin{proof}[Proof sketch]
The objective in \cref{eq:general-kf-quadratic} is strictly
convex in $\widetilde{\bftheta}$, so it admits a unique
minimizer characterized by the normal
equations in~\cref{eq:general-kf-quadratic-sol}.
Under the diffuse initialization
\citep[Chap.~5]{DurbinKoopman2001}, the negative log-posterior
of $(\bfvt_{1:n}, \widetilde{\bfy})$ induced by the
LGSSM in \cref{eq:scaled-state-model} matches that strictly
convex quadratic up to an additive constant independent of
$\widetilde{\bftheta}$;
the implied posterior in the identifiable working
coordinates is Gaussian, so its mean equals its mode and
therefore coincides with the unique minimizer of
\cref{eq:general-kf-quadratic}.
The full proof is given in \cref{sec:proof}.
\end{proof}

\begin{algorithm2e}[tb]
\DontPrintSemicolon
\SetAlgoLined
\caption[Consensus ADMM on paths]{Consensus ADMM for the multi-path objective in~\cref{eq:general-obj}.}
\label{alg:admm-tf-consensus}
\KwIn{Observations $\bfy$; selection matrices $\{\bfS_j\}$;
  divided-difference operators $\{D_{\bfx_j}^{(k)}\}$;
  penalty functions $\{h_j\}$ and tuning parameters $\{\lambda_j\}$;
  augmentation parameters $\rho,\gamma>0$;
  maximum iterations $L$; tolerance $\epsilon$.}
\KwOut{Estimated parameters $\htheta$.}
\BlankLine
Initialize $\bfz_j^{0}, \bfalpha_j^{0}, \bfu_j^{0}, \bfv_j^{0}$
for $j=1,\dots,J$\;
\For{$l = 1$ \KwTo $L$}{
  \For(\tcp*[f]{parallel across paths}){$j = 1,\dots,J$}{
    $\bfz_j^{l} \leftarrow$ solve~\cref{eq:admm-quadratic}
      via $\mathrm{KFS}$ (\cref{alg:kf-algo})\;
    $\bfalpha_j^{l} \leftarrow$ solve~\cref{eq:admm-penalty}
      via direct algorithms\;
    $\bfu_j^{l} \leftarrow \bfu_j^{l-1}
      + \bfalpha_j^{l} - D_{\bfx_j}^{(k)}\bfz_j^{l}$\;
  }
  $\bftheta^{l} \leftarrow
    \bfW
    \sum_j \bfS_j^\top(\bfz_j^{l}+\bfv_j^{l-1})$
    \tcp*{consensus}
  \For(\tcp*[f]{parallel across paths}){$j = 1,\dots,J$}{
    $\bfv_j^{l} \leftarrow \bfv_j^{l-1}
      + \bfz_j^{l} - \bfS_j\bftheta^{l}$\;
  }
  \If{primal and dual residuals $< \epsilon$}{
    \textbf{break}\;
  }
}
\KwRet{$\bftheta^{l}$}
\end{algorithm2e}

\section{Experimental results of the modified Kalman filter algorithm}
\label{sec:exp}

In this section, we directly evaluate the use of the Kalman filter algorithm for
solving linear systems as given in the optimization problem in
\cref{eq:general-kf-quadratic-sol}. 

\subsection{Experimental design}

We evaluate three linear system solvers on synthetic one-dimensional problems
with divided-difference regularization: sparse QR, sparse Cholesky, and our
modified diffuse Kalman filter (KF) solver. All solvers are invoked through a
common \texttt{R} interface with solvers implemented in \texttt{C++}.
Sparse QR is implemented using \texttt{Eigen::SparseQR} with \texttt{COLAMDOrdering}
and numerical column pivoting, while sparse Cholesky is implemented using Eigen's
built-in \texttt{SimplicialLDLT}, which computes a simplicial sparse ($LDL^\top$)
factorization with a fill-reducing ordering. We implement the modified diffuse
KF solver using the \texttt{Eigen} library for matrix operations. This common
\texttt{C++}/\texttt{Eigen} implementation environment provides a consistent
basis for comparison. The solvers are
compared in terms of numeric accuracy and computational time on a grid of problem
instances. Experiments are run on a MacBook Pro with an Apple M1 Pro chip, 32GB
RAM, and macOS 14.0. 
Dedicated banded Cholesky routines and optimized sparse
packages such as \texttt{CHOLMOD} provide alternative implementations of the
same Cholesky factorization class, with potential differences in ordering,
storage, and computational performance, but they operate on the same
coefficient matrix and do not remove its underlying conditioning; consequently, 
floating-point errors may be amplified into large errors in the computed solution.
For this reason, the latter implementation of Cholesky factorisation
is not included in the experiment.

\paragraph{Data generation.}
We create a design vector $\bfx \in \mathbb{R}^n$ and a ground-truth signal
$\bftheta \in \mathbb{R}^n$. The locations of the design vector $\bfx$ is
controlled by a parameter $p$ that determines the nonuniformity of the spacing
between points. For $p \in (0,\ 1)$, $n/2$ locations are sampled uniformly
between 1 and $(1-p)n/2$ with the remaining $n/2$ locations sampled between
$(1+p)n/2$ and $n$. In this way, the locations will be clustered into two
subintervals containing same number of locations, with a modifiable gap in
between. This directly investigates the major source of instability in the
linear system: high variation in the spacing of locations. Note that the same
effect would occur if $\widetilde{\bfW}$ in \cref{eq:general-kf-quadratic} had very high
variance but the spacing of points was regular (adjusting for $\lambda$). For
$p=0$ we use evenly spaced locations $\bfx=(1,\dots,n)^\top$. 

We examine the impact of this spacing for a variety of choices of $n$, and
orders of the divided difference matrix $k$. The specific experiment parameters
are as follows:
\begin{itemize}
  \item signal length $n \in [10^3,\ 10^5]$ with 20 equispaced values on a logarithmic scale;
  \item divided-difference order $k \in \{2,3,4,5\}$; and
  \item design dispersion parameter $p$ with 5 distinct options, between 50\% and 
  80\%, equally spaced on a logarithmic scale.
\end{itemize}
The true signal is an arbitrary sinusoid: $\bftheta=\sin(c\, \bfx)+c_0$, where $c=500/(\pi
n)$ and $c_0=10$. We use uniform weights $w_i=1/n$ and create $\bfy$ with
$$
\mathbf{y} =(I_n + (\Dk_\bfx)^\top \Dk_\bfx) \bftheta.
$$
This experimental design is a full factorial, with the sampling process repeated
30 times for each condition.

\subsection{Evaluation metrics}

Let $\hat{\bftheta}$ denote the estimated signal. Our primary accuracy metric is
the relative mean absolute error (relative MAE), with the explicit definition 
\begin{equation}
  \label{eq:rel-mae}
  \text{MAE} = \sum_{i=1}^n \lvert \hat{\theta}_i-\theta_i\rvert, \qquad
  \text{Relative MAE} = \frac{\text{MAE}}{\sqrt{\sum_{i=1}^n \lvert \theta_i\rvert}}.
\end{equation}
We also use the proportion of correct estimation (PCE), defined as
\begin{equation}
  \label{eq:pce}
  \text{PCE}=\frac{1}{n}\sum_{i=1}^n \onevec\left\{\lvert \hat{\theta}_i-\theta_i\rvert <\tau_o\right\},
\end{equation}
which counts the fraction of coordinates whose absolute estimation error is below
the tolerance $\tau_o$, set to $0.01$ below.
We briefly discuss PCE below as a diagnostic for solver reliability.
Detailed per-instance PCE results are reported in \cref{fig:prop-success} in
\cref{sec:exp-acc}. Other metrics yield the same
qualitative conclusions and are also given in \cref{sec:exp-acc}.

When $\bfx$ is highly nonuniform, high variance spacing can render
$(\Dk_\bfx)^\top \Dk_\bfx$ severely ill-conditioned. In these cases, the sparse
Cholesky decomposition tends to lose significant digits as conditioning worsens and
lacks pivoting in the SPD setting, reducing robustness near rank-deficiency. On
the other hand, sparse QR accumulates numeric error through fill-in and
pivoting, and can incur higher time and memory costs on the same sparsity
pattern compared to sparse Cholesky. Our KF-based solver maintains numerical
stability by propagating low-dimensional covariance factors through the
state-space formulation, preserving positive definiteness and mitigating
round-off amplification in ill-conditioned regimes. 

\begin{figure}[t]
  \centering
  \includegraphics[width=0.9\linewidth]{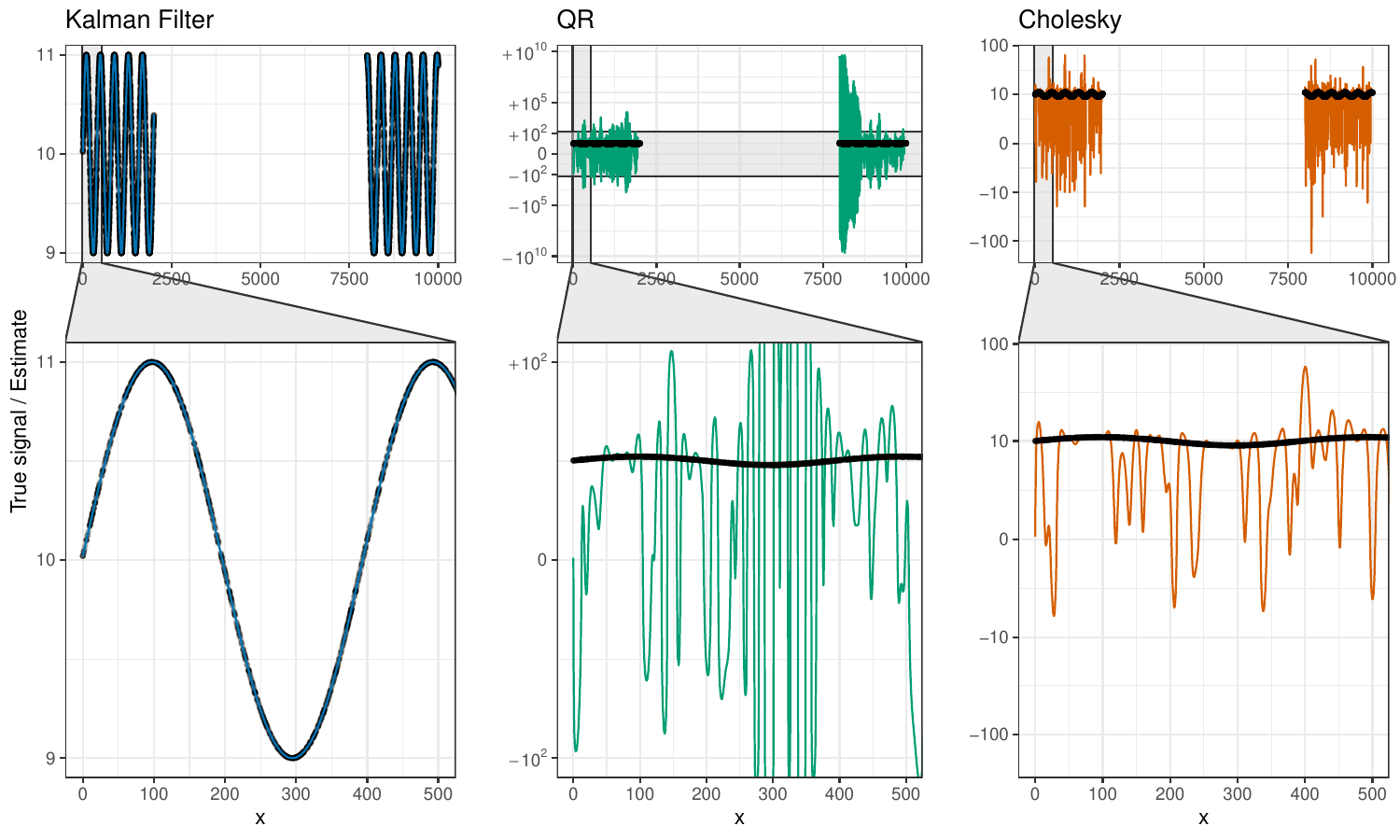}
  \caption{Estimates of $\bftheta$ with $k=5$ with $n=10^4$ and design dispersion 
  $p=.6$. The top panels show the estimates for the three linear system solvers 
  with the true signals in black dots throughout the entire domain. The bottom 
  panels zoom in the first 500 locations. Note that the $y$-axis scales differ 
  between the solvers and are spaced logarithmically.}
  \label{fig:exp-example}
\end{figure}

An example of the problematic behavior of sparse QR and Cholesky with
ill-conditioned systems is shown in \cref{fig:exp-example}, where the
coefficient matrix is
$A=n^{-1}I_n+(\Dk_\bfx)^\top\Dk_\bfx$, and its two-norm condition number is
over $10^{22}$ (computed using the largest and smallest singular values).
The upper panels show example estimates for each linear
system solver with $\bftheta$ shown in black dots (seen as lines) throughout 
the entire domain, while the bottom panels zoom in the first 500 locations. 
The KF solver provides stable estimates across the entire domain, while sparse 
QR and Cholesky suffer from significant errors in the nonuniform regions.
For a tolerance of 0.01, a large proportion of the estimates from sparse QR 
and Cholesky are outside the tolerance, while the KF solver provides stable 
estimates across the entire domain, with the proportion of correct estimation 
for KF, sparse Cholesky, and sparse QR equal to 99.54\%, 0.34\%, and 0.06\%, respectively.
This example illustrates the numerical stability of the KF solver in 
ill-conditioned systems.

\subsection{Accuracy comparison}

Accuracy metrics alone can be unreliable in some cases where sparse Cholesky and
QR malfunction. In the example above, while the Cholesky solution appears quite
poor, the relative MAE of sparse Cholesky is 0.755, compared to 0.005 for KF and
2167.7 for sparse QR. Therefore, to avoid erroneous conclusions about the
accuracy of the solvers when the PCE is low, we only calculate the accuracy
metrics on the subset of experiments where the PCE is greater than 50\%. We fix
the error tolerance to be 0.01. Under this criterion, we find that, for $k=4,5$,
the PCE of sparse Cholesky and QR are close to 0 for all 30 replicates, so we
will focus on $k=2,3$ for the accuracy comparison in the following discussion.
The detailed results of PCE per instance are reported in \cref{sec:exp-acc}.
\begin{figure}[t]
  \centering
  \includegraphics[width=0.9\linewidth]{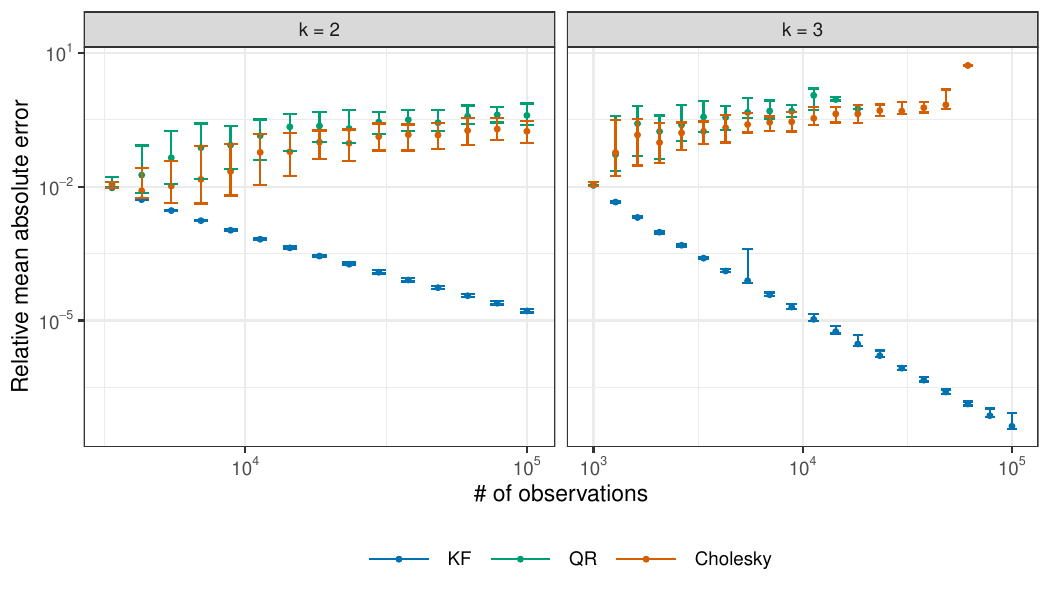}
  \caption{Relative MAE of three linear system solvers across $20$ problem sizes 
  for $k\in\{2,3\}$. Only experiments with PCE greater than 50\% are included. 
  Median relative MAE over the retained design scales and replicates is displayed 
  as dots, with 25th--75th percentile intervals shown as error bars. Both axes are 
  on a logarithmic scale.}
  \label{fig:acc-per-k}
\end{figure}

\cref{fig:acc-per-k} displays relative MAE, averaged over all design dispersions
$p$ and replications with PCE greater than 50\%, for all problem sizes $n$, and
$k=2,3$. The
medians for each problem size are displayed as dots, with 25th--75th percentile
intervals shown as error bars. As problem size increases, the relative MAE of the KF
decreases, while sparse Cholesky and QR increase. The KF
solver consistently achieves the lowest relative MAE across all problem sizes
and orders $k=2,3$, with sparse Cholesky being second best and sparse QR being
the worst. For simpler scenarios with $k=2$ and for small problem sizes with
$k=3$, the variation of relative MAE across design scales and across replicates
of KF is the smallest, while sparse Cholesky and QR exhibit larger variation.
For large problem sizes with $k=3$, the KF has relatively greater variation in
relative MAE because it remains above the PCE threshold across all design
scales. In contrast, some sparse Cholesky and QR configurations fall below
50\% PCE and are excluded, reducing their apparent variation.

\subsection{Running time comparison}

\begin{figure}[t]
  \centering
  \includegraphics[width=0.9\linewidth]{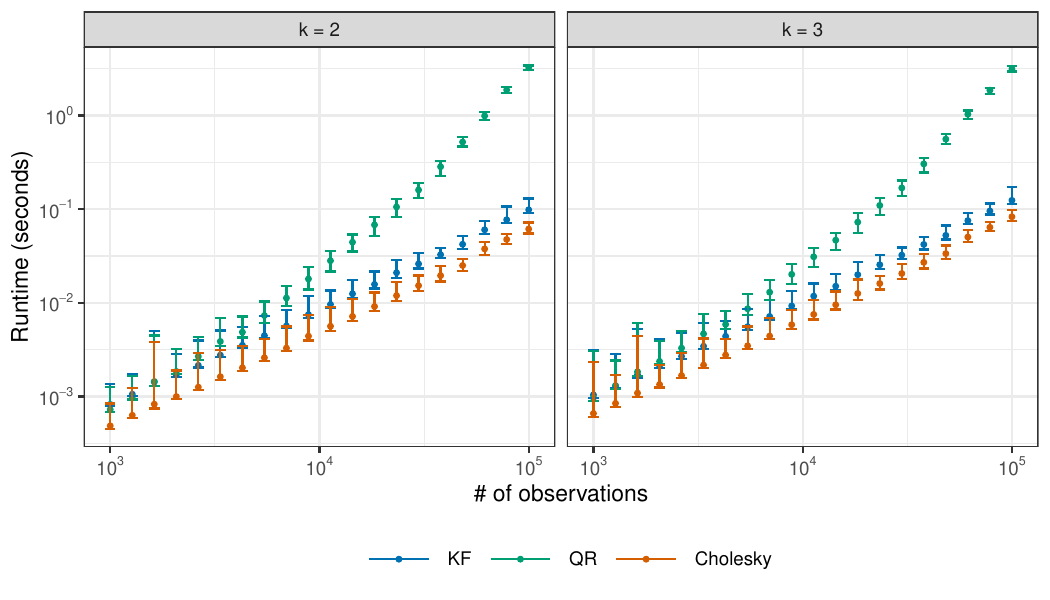}
  \caption{Runtime in seconds against problem size for $k=2,3$ across all design scales. 
  Median runtime over all design scales and 30 replicates is displayed as dots, with 
  5th--95th percentile intervals shown as error bars. Both axes are on a logarithmic scale.}
  \label{fig:time-k}
\end{figure}

\cref{fig:time-k} displays the median runtime of all design scales over 30
replicates as dots, with 5th--95th percentile intervals shown as error bars
so that the small between-replicate variation remains visible. Both axes
are on a logarithmic scale. The sparse Cholesky solver is consistently the fastest across
all problem sizes and orders $k=2,3$, with KF being slightly slower but
comparable, and sparse QR much slower. Both sparse Cholesky and KF scale near-linearly
in $n$ in practice, while sparse QR exhibits superlinear scaling due to fill-in
and pivoting overhead. A potential reason for KF's slight disadvantage relative
to sparse Cholesky is that, in our implementation, we first construct a sparse divided
difference matrix $\Dk_\bfx$ then select the nonzero entries. 
Future modifications to avoid this intermediate matrix construction 
in the implementation of a dependant function will result in speed gains. Sparse
QR is easily the slowest, with runtimes orders of magnitude higher than both KF
and sparse Cholesky on larger problems. Certain instances where there are no
correct estimates have been excluded from the figure. 

\subsection{Summary and discussion}

Across all replicates and dispersion levels~$p$, the ranking
of the three solvers is stable.
For divided-difference orders $k\in\{4,5\}$, sparse Cholesky
and sparse QR essentially never recover the signal: the
proportion of correctly estimated coordinates (PCE) drops
toward zero for every replicate, so the corresponding
relative errors reflect catastrophic error in the 
factorization rather than meaningful statistical summaries.
For $k\in\{2,3\}$, where the normal equations remain
marginally tractable for direct methods, all three solvers
achieve nontrivial PCE, but the KF solver still
attains the lowest relative MAE at every problem size
(\cref{fig:acc-per-k}).
The gap is not a small constant factor: as $n$ grows, the
KF relative MAE decreases, whereas Cholesky and QR
errors increase, tracking the growth in condition
number of $(\Dk_{\bfx})^\top\Dk_{\bfx}$ when the two-cluster
design becomes more extreme.

Turning to computation, \cref{fig:time-k} shows that this
accuracy comes at modest cost: sparse Cholesky is the
fastest method, the KF solver is typically within a small
multiplicative factor, and sparse QR is substantially slower
because of fill-in and pivoting.
The near-linear scaling of KF and Cholesky in~$n$ matches the
$O(nk^3)$ complexity analysis.
Because the inner linear system is invoked repeatedly
inside ADMM or proximal Newton, multiple solves at poor
accuracy could compound errors and lead to even worse
issues downstream, making a slightly slower but reliable
inner solver an attractive trade-off.

The dispersion parameter~$p$ modulates difficulty
through the conditioning of the design: larger~$p$ widens
the gap between the two design clusters, worsens the
condition number, and makes the KF advantage more
pronounced without changing the qualitative ranking of
runtimes.
\cref{sec:data} shows how the same KF backend
behaves on real data.

\section{Real data applications}
\label{sec:data}

In this section, we will demonstrate our methodology on applications with
path-like structured data, revisiting some of the examples from
\cref{sec:methods}. 

\subsection{Time-varying reproduction number estimation in Covid-19 pandemic}

This analysis builds on \cref{ex:rtestim} and retrospectively estimates the
instantaneous reproduction number from COVID-19 case reports in British
Columbia, Canada (March 2020--June 2024).
Given daily incident counts $\bfy = (y_1,\dots,y_n)^{\top}$ and
total infectiousness $\bfeta$ (the convolution of past counts with the
serial interval distribution), the estimator solves
\begin{equation}\label{eq:rt-ptf}
  \widehat{\calR} = \exp(\htheta)
  \quad\text{where}\quad
  \htheta
  = \Argmin{\bftheta\in\bbR^n}\;
    \bfeta^\top \exp(\bftheta)
    - \bfy^\top \bftheta
    + \lambda\,\snorm{\Dkk_{\bfx}\,\bftheta}_1;
\end{equation}
see \citet{liu2024rtestim} for details.
The Poisson negative log-likelihood
$\bfeta^{\top}\exp(\bftheta) - \bfy^{\top}\bftheta$ is
non-quadratic, so each proximal Newton iteration replaces it
by a weighted quadratic approximation.
Applying the proximal Newton method
within the ADMM framework in \cref{eq:admm-consensus}, each primal update 
takes the form of \cref{eq:general-kf-quadratic} with Newton-step working 
weights and responses, yielding a banded linear system
\begin{equation}\label{eq:rt-ls}
  \Big(\widetilde{\bfW} + \rho (\Dk_\bfx)^\top \Dk_\bfx\Big) \bftheta 
  = \widetilde{\bfW}\widetilde\bfy + \rho (\Dk_\bfx)^\top\widetilde\bfc,
\end{equation}
where $\widetilde{\bfW} = \diag(\eta_i\exp(\theta_i^{-}))$ collects the Newton-step 
working weights and $\widetilde{\bfy}$ the working responses,
solvable via \cref{alg:kf-algo}.

\begin{figure}[tb]
    \centering
    \includegraphics[width=0.9\textwidth]{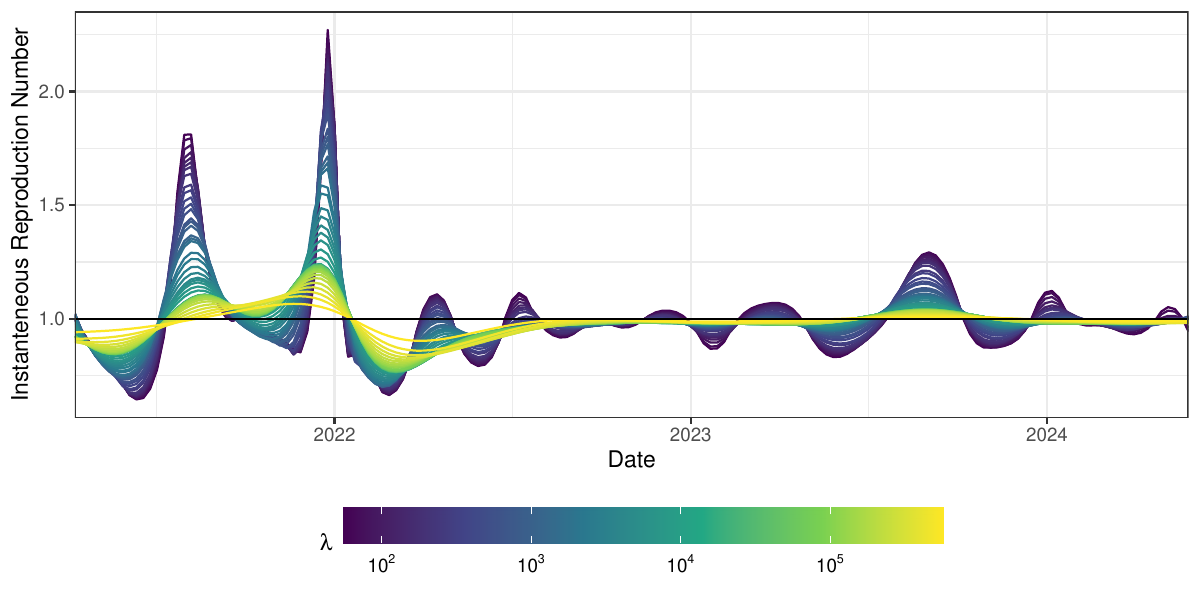}
    \caption[BC Covid-19 $\calR_t$ estimates across regularization levels]{COVID-19 reproduction number estimation in
    British Columbia, Canada, March 2020--June 2024.
    Curves correspond to different values of the
    regularization parameter $\lambda$ (increasing from
    purple to yellow). The solid black line indicates
    the critical threshold $R_t=1$.}
    \label{fig:rt-covid}
\end{figure}

\cref{fig:rt-covid} shows the resulting $\calR_t$ estimates
for several values of the regularization parameter
$\lambda$: smaller $\lambda$ yields more responsive
estimates that track short-term fluctuations, while larger
$\lambda$ produces smoother curves.
The estimates are consistent with known epidemiological
events in British Columbia, including the initial outbreak,
successive waves, and the transition toward endemic
transmission.

\subsection{Spatial temperature analysis}

\begin{figure}[tb]
    \centering
    \includegraphics[width=0.95\textwidth]{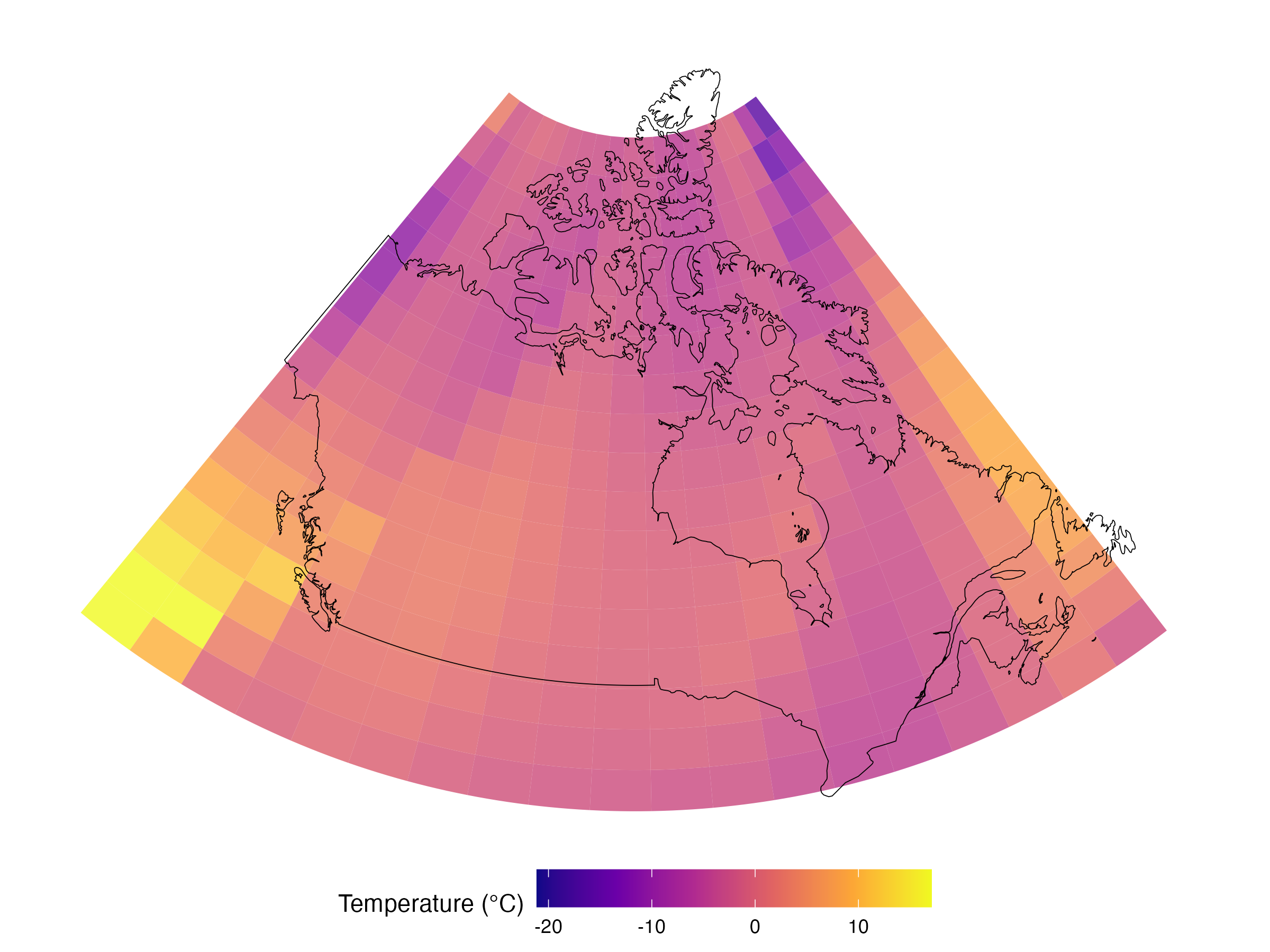}
    \caption[Spatial temperature field across Canada (October 1, 2010)]{Spatial temperature distribution across Canada
    on October 1, 2010. The smooth field is estimated
    using trend filtering with second-order divided
    differences along longitude and latitude. Warmer
    regions are shown in yellow, cooler in blue.}
    \label{fig:temp-grid}
\end{figure}

To illustrate the generality of the framework beyond
univariate time series, we estimate a smooth spatial
temperature field from weather stations across Canada.
We use a Canadian daily temperature dataset following
the same data setup as
\citet{sadhanala2024exponential}, who obtained daily
mean temperatures from Environment and Climate Change
Canada (ECCC) weather stations via the
\texttt{weathercan} \textsf{R} package
\citep{lazerte2018weathercan}.
We extract observations for October~1, 2010.
After discarding stations with missing data on the target
date, the observations are arranged on an $80 \times 36$
latitude--longitude grid ($n = 2{,}880$ spatial points)
via nearest-neighbor assignment.
The observations are regularized with second-order divided
differences along both spatial dimensions, yielding a
consensus ADMM problem with $m_1 + m_2$ paths:
\begin{equation} \label{eq:temp-ptf}
  \htheta_{\mathrm{temp}}
  = \Argmin{\bftheta \in \bbR^n}\;
  \fr{2}\norm{\bfy - \bftheta}_2^2
  + \lambda
  \sum_{j=1}^{m_1+m_2}
  \snorm{\Dkk\,\bftheta_j}_1.
\end{equation}
Each pathwise subproblem is a banded linear system solved
by the KF algorithm via \cref{alg:kf-algo}.
The KF solver handles the irregular spacing of
weather stations naturally, as the time-varying transition
matrices in the state-space formulation automatically
adapt to non-uniform design points.
\cref{fig:temp-grid} shows the estimated temperature
field on October 1, 2010.
Spatial smoothing of this kind is useful in climate
science: the estimated field interpolates between stations,
providing temperature estimates at unmonitored locations,
while the penalty controls the spatial roughness of the
interpolant.

\section{Discussion}
\label{sec:disc}

This manuscript has developed a numerically stable solver for the banded linear
systems that arise as inner subproblems in smoothness-regularized non-parametric
regression on path-like data structures. The solver rests on the classical
equivalence between penalized least squares and Bayesian state-space inference:
every pathwise quadratic subproblem produced by the consensus ADMM decomposition
can be rewritten as a posterior-mean computation in a linear Gaussian
state-space model whose state dimension equals the divided-difference order $k$.
The forward Kalman filter and the backward modified Bryson-Frazier smoother
then recover the solution in $O(nk^3)$ time without assembling or factorizing
the full coefficient matrix.

The primary contribution is algorithmic rather than statistical: the
Kalman-filter solver computes the same estimator as a direct banded Cholesky or
QR factorization, but does so by propagating low-dimensional covariance matrices
that are much less sensitive to the conditioning of the normal equations. This
distinction matters most when the design points are unevenly spaced or when the
working weights produced by proximal Newton linearization vary widely, both of
which inflate the condition number of the banded system and can cause direct
solvers to deliver solutions dominated by floating-point error. The Kalman
approach eliminates these difficulties by operating on $k \times k$
matrices at each time step, inheriting the well-studied numerical stability of
covariance-update formulas. Our synthetic experiments confirm that, for
higher-order differences ($k \geq 4$), the KF solver maintains accuracy where
both sparse Cholesky and QR fail, while remaining competitive in runtime. The
real-data applications---reproduction-number estimation for COVID-19 and spatial
temperature smoothing on grids---further demonstrate the practical utility of
the framework in settings where the inner linear system is repeatedly invoked
within an iterative outer loop.

From a software perspective, the solver has been released as part of the
\href{https://github.com/glmgen/trendfilter}{\texttt{glmgen/trendfilter}}
package: a \texttt{C++} core wrapped in \texttt{R} functions that serves
as a drop-in replacement for direct linear-system solvers, requiring
no changes to the outer algorithm or its convergence guarantees.

The framework has several limitations. First, the path-based decomposition
requires that the penalty decomposes across paths; penalties that couple
multiple paths simultaneously (e.g., nuclear norm regularization) fall outside
its scope. More broadly, the KF solver does not handle the standard Lasso with
a general design matrix, though it could be applied to deconvolution problems
provided the bandwidth of the observation operator is not too wide. 
Second, the ADMM augmentation
parameters $\rho$ and $\gamma$ are currently fixed; adaptive strategies for
their selection may reduce the number of outer iterations required for
convergence. Finally, while we demonstrate the framework on trees and grids,
extending the path decomposition to more general graph topologies (e.g., planar
graphs or road networks) remains an open direction for future work.

\section*{Acknowledgements}

We thank Ryan Tibshirani and Addison Hu for their contributions 
to the software implementation and for their valuable feedback. 
We acknowledge the support of the Natural Sciences and Engineering 
Research Council of Canada (NSERC), RGPIN-2021-02618 and ALLRP 581756-23.
Cette recherche a été financée par le Conseil de recherches 
en sciences naturelles et en génie du Canada (CRSNG), RGPIN-2021-02618 et ALLRP 581756-23.

\addcontentsline{toc}{chapter}{Bibliography}
\bibliographystyle{ref/rss}
\bibliography{ref/tf_cited}

\appendix
\section{Mathematical details}
\label{sec:math-details}

\subsection{Proof of \cref{prop:equiv}}
\label{sec:proof}

\begin{proof}
\label{proof:equiv}

Let $D := \Dk_\bfx \in \reals^{(n-k)\times n}$ and write the
objective in~\cref{eq:general-kf-quadratic} as
\begin{equation}\label{eq:proof-obj}
    Q(\widetilde{\bftheta})
    \;:=\;
    (\widetilde{\bfy}-\widetilde{\bftheta})^{\top}
      \widetilde{\bfW}\,
    (\widetilde{\bfy}-\widetilde{\bftheta})
    \;+\;
    \lambda\,
    (D\widetilde{\bftheta}-\widetilde\bfc)^{\top}
    (D\widetilde{\bftheta}-\widetilde\bfc).
\end{equation}
Since $\widetilde{\bfW} \succcurlyeq \bfo$ is a non-negative diagonal matrix and
$\lambda > 0$, the Hessian
$\nabla^2 Q = 2(\widetilde{\bfW} + \lambda D^{\top}D)$
is positive definite whenever $\widetilde{\bfW} + \lambda D^{\top}D \succ 0$, which
holds by assumption.
Hence $Q$ is strictly convex and admits a unique minimizer
$\widetilde{\bftheta}^{\star}$ satisfying the normal equations
\begin{equation}\label{eq:proof-normal}
    (\widetilde{\bfW} + \lambda\,D^{\top}D)\,\widetilde{\bftheta}^{\star}
    \;=\;
    \widetilde{\bfW}\,\widetilde{\bfy} + \lambda\,D^{\top}\widetilde\bfc,
\end{equation}
which is \cref{eq:general-kf-quadratic-sol}.

\paragraph{Step 1: Joint log-density of the LGSSM.}
Consider the LGSSM in~\cref{eq:scaled-state-model} with state
$\bfvt_t \in \reals^k$ and observation $\widetilde{y}_t$.
The joint log-density of the latent states and observations is
\begin{equation}\label{eq:proof-logp}
    \log p(\bfvt_{1:n},\widetilde{\bfy})
    \;=\;
    \log p(\bfvt_1)
    + \sum_{t=2}^{n} \log p(\bfvt_t \mid \bfvt_{t-1})
    + \sum_{t=1}^{n} \log p(\widetilde{y}_t \mid \bfvt_t).
\end{equation}
The transition density contributes
\[
  \log p(\bfvt_t \mid \bfvt_{t-1})
  = -\tfrac{1}{2\sigma_{\eta,t}^2}
    (\bfe_1^{\top}\bfvt_t - \bfe_1^{\top}\bfM_{t-1}\bfvt_{t-1}
     - \bfe_1^{\top}\bfc_{t-1})^2
    + \text{const},
\]
and the observation density contributes
$\log p(\widetilde{y}_t \mid \bfvt_t)
  = -\tfrac{1}{2\resvart}
    (\widetilde{y}_t - \bfe_1^{\top}\bfvt_t)^2
    + \text{const}$.
By the construction in \cref{sec:method-simple}, the coordinate
$\theta_t = \bfe_1^{\top}\bfvt_t$ for each $t$, and the transition
innovations encode the rows of $D\widetilde{\bftheta} - \widetilde\bfc$.
Collecting terms, one obtains
\begin{equation}\label{eq:proof-logp-quad}
    -2\log p(\bfvt_{1:n},\widetilde{\bfy})
    \;=\;
    Q(\widetilde{\bftheta})
    - 2\log p(\bfvt_1)
    + \text{const},
\end{equation}
where ``const'' gathers terms independent of
$\widetilde{\bftheta}$, and $Q$ is exactly the objective
in~\cref{eq:proof-obj}.

\paragraph{Step 2: Posterior mean equals the minimizer.}
The conditional distribution
$p(\widetilde{\bftheta} \mid \widetilde{\bfy})$ induced by the
LGSSM is Gaussian, so its mean equals its mode.
From \cref{eq:proof-logp-quad}, the negative log-posterior
$-\log p(\widetilde{\bftheta} \mid \widetilde{\bfy})
 \propto \tfrac{1}{2}Q(\widetilde{\bftheta})
   - \log p(\bfvt_1)$,
and the mode is determined by the same normal equations
\cref{eq:proof-normal} once the prior contribution is handled.
With the diffuse initialization
$\bfvt_1 \sim N(\mathbf{0},\kappa I_k)$,
$\kappa \to \infty$
\citep[Chap.~5]{DurbinKoopman2001}, the prior precision
$\kappa^{-1}I_k \to \mathbf{0}$ and the prior term vanishes from
the normal equations.
Thus the conditional precision of
$\widetilde{\bftheta} \mid \widetilde{\bfy}$ equals
$\widetilde{\bfW} + \lambda D^{\top}D$, and the Kalman smoother returns the
Gaussian posterior mean \citep{DurbinKoopman2001}, which coincides
with $\widetilde{\bftheta}^{\star}$.
This algebraic equivalence between the Kalman recursion and
a sparse Cholesky factorization of the system in~\cref{eq:proof-normal}
was established by \citet{eubank2002equivalence}.

\paragraph{Step 3: Diffuse limit.}
Replace the improper flat prior on $\bfvt_1$ by the proper
sequence $\bfvt_1 \sim N(\mathbf{0}, \kappa I_k)$ with
$\kappa \to \infty$, implemented via the diffuse decomposition
$P_{0|0} = \kappa P_{0|0}^{\infty} + P_{0|0}^{\ast}$
as in \citet[Chap.~5]{DurbinKoopman2001} and
\cref{sec:linsys-algo}.
The limiting posterior mean of each identifiable coordinate of
$\widetilde{\bftheta}$ agrees with the minimizer of the limiting
quadratic, which is again characterized by~\cref{eq:proof-normal}.
\end{proof}

\subsection{Lemmas for the Kalman filter algorithm}
\label{sec:append-lemma}

\begin{lemma}[Kalman filter forward propagation]
    For $t=k+1,\cdots,n$, given the distribution of $x_{t-1|t-1}$, the 
    expectation and variance-covariance matrix of states 
    $x_{t\vert t-1}$ giving observations $Y_{t-1}$ are respectively 

    \begin{equation}
      \begin{split}
        \hat{x}_{t\vert t-1} &= T_{s,t} \hat{x}_{t-1\vert t-1} + \bfc_{s,t}, \\
        P_{t\vert t-1} &= T_{s,t} P_{t-1\vert t-1} \lr{T_{s,t}}^{\top} + Q_{s,t}.
      \end{split}
    \end{equation}
    These equations are called Kalman filter propagation equations. 
    
    Using the observation equation, the expectation and 
    variance-covariance matrix of states $x_{t\vert t}$ 
    giving observations $Y_t$ are respectively  
    \begin{equation}
      \begin{split}
        \hat{x}_{t\vert t} &= \hat{x}_{t\vert t-1} + \frac{1}{f_t}K_t v_t, \\
        P_{t\vert t} &= \lr{I - \frac{1}{f_t}K_t \bfz^{\top}} P_{t\vert t-1}, 
      \end{split}
    \end{equation}
    where $K_t = P_{t\vert t-1}\bfz$ is the Kalman gain, 
    $f_t = \bfz^{\top} K_t + \sigma_{\varepsilon,w_t}^2$ is a scalar.
\end{lemma}

\begin{lemma}[Backward state smoothing]
    For $t=n,\cdots,k+1$, given distributions of states $x_{t\vert t}$ given observations up until time $t$, for $t=n,\cdots,k+1$, the smoothed states $\hat{x}_{t\vert n}$ given all observations are 
    \begin{equation}
      \begin{split}
        \hat{x}_{t\vert n} &= \hat{x}_{t\vert t} - P_{t\vert t} \hat{\lambda}_t, \\
        \tilde{\lambda}_t &= -\frac{v_t}{f_t} \bfz + \lr{I - \frac{1}{f_t} K_t \bfz^{\top}} \hat{\lambda}_t, \\
        \hat{\lambda}_{t-1} &= \lr{T_{s,t}}^{\top} \tilde{\lambda}_{t} 
      \end{split}
    \end{equation}
    with $\hat{\lambda}_n = 0$. 
    Therefore, for $t=n,\cdots,k+1$, the estimated parameter $\hat{\theta}_t$ that solves \cref{eq:general-kf-quadratic} is given as the first component of $\hat{x}_t$, denoted $\hat{x}_{t,1}$, i.e., 
    \begin{equation}
        \hat{\theta}_t = \hat{x}_{t\vert t, 1} - P_{t\vert t, (1,.)} \hat{\lambda}_t, 
    \end{equation}
    where $a_{t\vert t, 1}$ is the first component of $a_{t\vert t}$ and $P_{t\vert t, (1,.)}$ is the first row of $P_{t\vert t}$. 

\begin{proof}
    We largely follow the proof of modified Bryson-Frazier (MBF) smoother in \cite{gibbs2010square}. 
    Define a combined vector of filtered and smoothed estimates of states and the corresponding variance-covariance matrix as, for $i,j,t=n,\cdots,k+1$, 
    $\bar{x}_{j, i\vert t} := \begin{pmatrix} \hat{x}_{j\vert t} \\ \hat{x}_{i\vert t} \end{pmatrix} \in \bbR^{2k}$ and 
    $\bar{P}_{j, i\vert t} := \begin{pmatrix}
            P_{j\vert t} & C_{j, i\vert t} \\
            (C_{j,i\vert t})^{\top} & P_{i\vert t}
    \end{pmatrix} \in\bbR^{2k\times 2k}$. 
    By Kalman filter propagation in Lemma 2, 
    \begin{equation}
        \begin{split}
            \bar{x}_{t,i\vert t-1} &= \begin{pmatrix}
                T_{s,t} & 0\\
                0 & I_k
            \end{pmatrix} \bar{x}_{t-1,i\vert t-1}, \\
            \bar{P}_{t,i\vert t-1} &= \begin{pmatrix}
                P_{t\vert t-1} & T_{s,t} C_{t-1,i\vert t-1} \\
                (T_{s,t} C_{t-1,i\vert t-1})^{\top} & P_{i\vert t-1} 
            \end{pmatrix},
        \end{split}
    \end{equation}
    where $C_{t,i\vert t-1} = Cov(\hat{x}_{t\vert t-1}, \hat{x}_{i\vert t-1}) = Cov(T_{s,t}\hat{x}_{t-1\vert t-1}, \hat{x}_{i\vert t-1}) = T_{s,t} Cov(\hat{x}_{t-1\vert t-1}, \hat{x}_{i\vert t-1}) = T_{s,t} C_{t-1,i\vert t-1}$.

    Recall the Kalman gain at time $t$ given $Y_{t-1}$ in forward propagation $K_t = P_{t\vert t-1} \bfz$ and $f_t = \bfz^{\top}K_t + \sigma_{\varepsilon, w_t}^2$. Define the combined Kalman gain as $\bar{K}_{i,t} := \begin{pmatrix}
        K_{t} \\ K^{\dagger}_{i,t}
    \end{pmatrix}\in\bbR^{2k}$, where $K_{i,t}^{\dagger} := (C_{t,i\vert t-1})^{\top}\bfz$ with $K_{i,t}^{\dagger}=K_{t}$ if $i=t$, 
    and $\bar{\bfz} = \begin{pmatrix}
        \bfz \\ 
        \boldsymbol{0}
    \end{pmatrix}\in\bbR^{2k}$.
    Denote $B_{t} := I_{k} - \frac{1}{f_t}K_{t}\bfz^{\top} = I_k - \frac{1}{f_t}P_{t\vert t-1}\bfz\bfz^{\top}$, so that $P_{t\vert t} = B_{t}P_{t\vert t-1}$, and then
    the prediction update at time $t$ is 
    \begin{equation}
        \begin{split} 
            \bar{x}_{t,i\vert t} &= \bar{x}_{t,i\vert t-1} + \frac{v_t}{f_t} \bar{K}_{i,t} , \\
            \bar{P}_{t,i\vert t} &=  \begin{pmatrix}
                P_{t\vert t} & C_{t,i\vert t} \\
                (C_{t,i\vert t})^{\top} & P_{i\vert t}
            \end{pmatrix} \\
            & = \lr{I_{2k} - \frac{1}{f_t}\bar{K}_{i,t}\bar{\bfz}^{\top}} \bar{P}_{t,i\vert t-1}\\
            & = 
            \begin{pmatrix}
                B_t & \boldsymbol{0} \\
                -\frac{1}{f_t} C_{t,i\vert t-1}^{\top}\bfz \bfz^{\top} & I_k
            \end{pmatrix} 
            \begin{pmatrix}
                P_{t\vert t-1} & C_{t,i\vert t-1} \\
                (C_{t,i\vert t-1})^{\top} & P_{i\vert t-1}
            \end{pmatrix},
        \end{split}
    \end{equation}
    where the recursion of variance-covariance matrix between the filtered and smoothed states is given as 
    $C_{t,i\vert t} = B_t C_{t,i\vert t-1}$.

    Therefore, the expected smoothed states are given as $\hat{x}_{i\vert t} = \hat{x}_{i\vert t-1} + \frac{v_t}{f_t} K^{\dagger}_{i,t}$. 
    Taking $t = n$ gives, for $i=n-1,\cdots,k+1$, 
    \begin{equation}
        \begin{split}
            \hat{x}_{i\vert n} &= \hat{x}_{i\vert n-1} + \frac{v_n}{f_n} K^{\dagger}_{i,n} \\
            &= \hat{x}_{i\vert n-2} + \frac{v_{n-1}}{f_{n-1}} K^{\dagger}_{i,n-1} + \frac{v_n}{f_n} K^{\dagger}_{i,n} \\
            & \vdots \\
            &= \hat{x}_{i\vert i} + \sum_{j = i+1}^{n} \frac{v_j}{f_j} K^{\dagger}_{i,j}
        \end{split}
    \end{equation}
    We then need to expand the Kalman gain for smoothed states to rewrite the recursion using the filtered states and the corresponding variance-covariance matrices computed during the forward propagation. 
    
    For $i=n-1$,
    \[
        \begin{aligned}
            \hat{x}_{n-1\vert n}
                &= \hat{x}_{n-1\vert n-1} + \frac{v_n}{f_n} K_{n-1, n}^{\dagger} \\
                &= \hat{x}_{n-1\vert n-1} + \frac{v_n}{f_n} (C_{n,n-1\vert n-1})^{\top} \bfz \\
                &= \hat{x}_{n-1\vert n-1} + \frac{v_n}{f_n} (P_{n-1\vert n-1})^{\top} (T_{s,n})^{\top}\bfz.
        \end{aligned}
    \]
    Since $i=n-2$, there's a recursion of $K^{\dagger}_{i,j}$, which depends on the covariance matrix between the filtered and smoothed states, so let's find the recursion of the covariance first.

    For $j<t$,
    \[
        \begin{aligned}
            C_{t,i\vert t}
                &= B_t T_{s,t} C_{t-1,i\vert t-1} \\
                &= B_t T_{s,t} (B_{t-1} T_{s,t-1} \cdots (B_{j+1} T_{s,j+1} C_{j,i\vert j})).
        \end{aligned}
    \]
    Let $U_{t,j+1}:=B_t T_{s,t} B_{t-1}T_{s,t-1}\cdots B_{j+1} T_{s,j+1}$, then $C_{t,i\vert t} = U_{t,j+1}C_{j,i\vert j}$ and $U_{t,j} = U_{t,j+1} B_j T_{s,j}$ for $j+1\leq t$. If $j+1>t$, $U_{t,j+1}=I_k$.
    Take $i=j$, $C_{t,i\vert t} = U_{t,i+1}P_{i\vert i}$. For $i=n-1,\cdots,k+1$, given the last smoothed states $\hat{x}_{n\vert n}$, 
    \begin{equation}
        \begin{split}
            \hat{x}_{i\vert n} = \hat{x}_{i\vert i} + (P_{i\vert i})^{\top} \lr{\sum_{j = i+1}^{n} (U_{j-1,i+1})^{\top} (T_{s,j})^{\top} \frac{v_j}{f_j}}\bfz.
        \end{split}
    \end{equation}
    For $i=n,\cdots,k+1$, the recursion is given as 
    \begin{equation}
        \begin{split}
            \hat{x}_{i\vert n} &= \hat{x}_{i\vert i} + P_{i\vert i} \hat{\lambda}_i, \\
            \tilde{\lambda}_{i} &= B_{i}^{\top} \hat{\lambda}_{i} + \frac{v_i}{f_i}\bfz, \\
            \hat{\lambda}_{i-1} &= (T_{s,i})^{\top} \tilde{\lambda}_i,
        \end{split}
    \end{equation}
    with $\hat{\lambda}_n = 0$ and $B_i = I_k - \frac{1}{f_i}K_i\bfz^{\top}$.
    Alternatively, the recursion can also be rewritten as 
    \begin{equation}
        \begin{split}
            \hat{x}_{i\vert n} &= \hat{x}_{i\vert i} - P_{i\vert i} \hat{\lambda}_i, \\
            \tilde{\lambda}_{i} &= B_{i}^{\top} \hat{\lambda}_{i} - \frac{v_i}{f_i}\bfz, \\
            \hat{\lambda}_{i-1} &= (T_{s,i})^{\top} \tilde{\lambda}_i. 
        \end{split}
    \end{equation}
    
\end{proof}
\end{lemma}

\begin{lemma}[Diffuse initialization]
    For $t=1,\cdots,k$, the recursion of initial diffuse is 
      \begin{equation}
        \begin{split}
          \hat{x}_{t\vert t-1} &= T_{s,k+1} \hat{x}_{t-1\vert t-1}, \\
          P_{t\vert t-1}^{\ast} &= T_{s,k+1} P^{\ast}_{t-1\vert t-1} (T_{s,k+1})^{\top} + Q_{s,k+1}, \\
          P_{t\vert t-1}^{\infty} &= T_{s,k+1} P^{\infty}_{t-1\vert t-1} (T_{s,k+1})^{\top}. 
        \end{split}
      \end{equation}
      The prediction recursion is
      \begin{equation}
        \begin{split}
          \hat{x}_{t\vert t} &= \hat{x}_{t\vert t-1} + \frac{v_t}{f^{\infty}_t} K_t^{\infty}, \\
          P_{t\vert t}^{\infty} &= P_{t\vert t-1}^{\infty} - \frac{1}{f_t^{\infty}} K_t^{\infty} (K_t^{\infty})^{\top}, \\
          P_{t\vert t}^{\ast} &= P_{t\vert t-1}^{\ast} - \frac{1}{f_t^{\infty}} K_t^{\infty} (K_t^{\ast})^{\top} - \frac{1}{f_t^{\infty}} K_t^{\ast} (K_t^{\infty})^{\top} + \frac{1}{(f_t^{\infty})^2} K_t^{\infty} (K_t^{\infty})^{\top},
        \end{split}
      \end{equation}
      where $v_t = y_t - \bfz^{\top} \hat{x}_{t\vert t-1}$, $K^{\infty}_t = P^{\infty}_{t\vert t-1} \bfz, K^{\ast}_t = P_{t\vert t-1}^{\ast}\bfz$, $f_t^{\infty} = \bfz^{\top} K^{\infty}_t$ and $f_t^{\ast} = \bfz^{\top}K^{\ast}_t + \sigma_{\varepsilon, w_{t}}^2$.

\begin{proof}
    We assume the prior mean as $\hat{x}_{0\vert 0} = \boldsymbol{0}$ and assume uninformative variance, i.e., $P_{0\vert 0} = \kappa I_k$ with $\kappa\to\infty$. Let $P_{t\vert j} = \kappa P^{\infty}_{t\vert j} + P_{t\vert j}^{\ast}$ for each $t=1,\cdots,k, j=t, t-1$. 
    We use a constant initial transition matrix $T_{s,t}=T_{s,k+1}$ with no mean adjustment, i.e., $\bfc_{s,t}=\boldsymbol{0}$, for each $t=1,\cdots,k$, so that the variance-covariance matrix on disturbance $\boldsymbol{\eta}_{s,t}$ is $Q_{s,t} = Q_{s,k+1}$. 

    The state update is the same as the standard forward propagation
    \begin{equation}
        \hat{x}_{t\vert t-1} = T_{s,t} \hat{x}_{t-1\vert t-1}
    \end{equation} 
    with a prior mean $\boldsymbol{0}$, so that $\hat{x}_{1\vert 0}=0$. 
    The variance-covariance matrix update is 
    \begin{equation}
        \begin{split}
            P_{t\vert t-1} &= T_{s,k+1} P_{t-1\vert t-1} (T_{s,k+1})^{\top} + Q_{s,k+1} \\
            &= T_{s,k+1} (\kappa P_{t-1\vert t-1}^{\infty} + P_{t-1\vert t-1}^{\ast}) (T_{s,k+1})^{\top} + Q_{s,k+1} \\
            &= \kappa T_{s,k+1} P_{t-1\vert t-1}^{\infty}(T_{s,k+1})^{\top} + T_{s,k+1}P_{t-1\vert t-1}^{\ast}(T_{s,k+1})^{\top} + Q_{s,k+1}, \\
            &= \kappa P_{t\vert t-1}^{\infty} + P_{t\vert t-1}^{\ast}, 
        \end{split}
    \end{equation}
    so that
    \begin{equation}
        \begin{split}
            P_{t\vert t-1}^{\infty} &= T_{s,k+1} P_{t-1\vert t-1}^{\infty}(T_{s,k+1})^{\top} \\
            P_{t\vert t-1}^{\ast} &= T_{s,k+1}P_{t-1\vert t-1}^{\ast}(T_{s,k+1})^{\top} + Q_{s,k+1}.
        \end{split}
    \end{equation}
    The prediction steps in initial diffuse depends on the inverse of $f_t$. We adopt the approximation:   
$f_t^{-1} = \frac{1}{\kappa} (f^{\infty}_{t})^{-1} - \frac{1}{\kappa^2} (f_t^{\infty})^{-1} f_t^{\ast} (f_t^{\infty})^{-1}$. 
    The posterior mean is  
    \begin{equation}
        \begin{split}
            \hat{x}_{t\vert t} &= \hat{x}_{t\vert t-1} + K_t v_t (f_t)^{-1} \\
            &= \hat{x}_{t\vert t-1} + \lr{\kappa K_1^{\infty} + K_1^{\ast}} v_t \lr{\frac{1}{\kappa f^{\infty}_{t}} - \frac{f_t^{\ast}}{\kappa^2 (f_t^{\infty})^{2}} }, \\
            &= \hat{x}_{t\vert t-1} + \lr{ K_1^{\infty}\frac{v_t}{f_t^{\infty}} + \frac{1}{\kappa} K_t^{\ast}\frac{v_t}{f_t^{\infty}}  - \frac{1}{\kappa} K_1^{\infty}\frac{v_t f_t^{\ast}}{(f_t^{\infty})^{2}} - \frac{1}{\kappa^2} K_1^{\ast} \frac{v_t f_t^{\ast}}{(f_t^{\infty})^{2}} } \\
            &= \hat{x}_{t\vert t-1} + K_1^{\infty}\frac{v_t}{f_t^{\infty}} \text{ as } \kappa\to\infty,
        \end{split}
    \end{equation}
    where 
    \begin{equation}
        \begin{split}
            K_t &= P_{t\vert t-1} \bfz = (\kappa P_{t\vert t-1}^{\infty} + P^{\ast}_{t\vert t-1}) \bfz, \\
            &= \kappa \lr{P_{t\vert t-1}^{\infty}\bfz} + \lr{P^{\ast}_{t\vert t-1}\bfz}, \\
            &= \kappa K_t^{\infty} + K_t^{\ast}, \\
            f_t &= \bfz K_t + \sigma_{\varepsilon, w_t}^2 = \bfz (\kappa K_t^{\infty} + K_t^{\ast}) + \sigma_{\varepsilon, w_t}^2, \\
            &= \kappa \lr{\bfz K_t^{\infty}} + (\bfz K_t^{\ast} + \sigma_{\varepsilon, w_t}^2), \\
            &= \kappa f_t^{\infty} + f_t^{\ast}
        \end{split}
    \end{equation}
    and the posterior variance-covariance matrix is
    \begin{equation}
        \begin{split}
            P_{t\vert t} =& (I_k - K_t \bfz (f_t)^{-1}) P_{t\vert t-1} \\
            =& P_{t\vert t-1} - \lr{\kappa K_t^{\infty} + K_t^{\ast}} \bfz \lr{\frac{1}{\kappa f^{\infty}} - \frac{f_t^{\ast} }{\kappa^2 (f_t^{\infty})^2}} P_{t\vert t-1}, \\
            =& \kappa P_{t\vert t-1}^{\infty} - \kappa K_t^{\infty}\bfz^{\top} P_{t\vert t-1}^{\infty}\frac{1}{f_t^{\infty}} \\
                & + P_{t\vert t-1}^{\ast} - K_t^{\infty} \bfz^{\top} P_{t\vert t-1}^{\ast}\frac{1}{f_t^{\infty}} 
                    - K_t^{\ast} \bfz^{\top} P_{t\vert t-1}^{\infty}\frac{1}{f_t^{\infty}} + 
                    K_t^{\infty} \bfz^{\top} P_{t\vert t-1}^{\infty}\frac{f_t^{\ast}}{(f_t^{\infty})^2} + O(\frac{1}{k}), 
        \end{split}
    \end{equation}
    where $O(\frac{1}{k})$ includes terms approaching $0$ as $k\to\infty$, 
    so that 
    \begin{equation}
        \begin{split}
            P_{t\vert t}^{\infty} &= P_{t\vert t-1}^{\infty} - K_t^{\infty}\bfz^{\top} P_{t\vert t-1}^{\infty}\frac{1}{f_t^{\infty}} \\
            P_{t\vert t}^{\ast} &= P_{t\vert t-1}^{\ast} - K_t^{\infty} \bfz^{\top} P_{t\vert t-1}^{\ast}\frac{1}{f_t^{\infty}} 
            - K_t^{\ast} \bfz^{\top} P_{t\vert t-1}^{\infty}\frac{1}{f_t^{\infty}} + 
            K_t^{\infty} \bfz^{\top} P_{t\vert t-1}^{\infty}\frac{f_t^{\ast}}{(f_t^{\infty})^2} \\
            &= P_{t\vert t-1}^{\ast} - K^{\infty}_t (K_t^{\ast})^{\top} \frac{1}{f_t^{\infty}} - K^{\ast}_t (K_t^{\infty})^{\top} \frac{1}{f_t^{\infty}} + K^{\infty}_t (K_t^{\infty})^{\top} \frac{f_t^{\ast}}{(f_t^{\infty})^2}, 
        \end{split}
    \end{equation}
    where $K_t^{\infty} = P_{t\vert t-1}^{\infty} \bfz$, $K_t^{\ast} = P_{t\vert t-1}^{\ast} \bfz$ and $P_{t\vert t-1}$ is symmetric.

\end{proof}
\end{lemma}

\begin{lemma}[Initial state smoothing] 
    Since $\hat{\lambda}_t$ depends on the inverse of $f_t$, it can be written as $\hat{\lambda}_t := \hat{\lambda}_t^{(0)} + \frac{1}{\kappa}\hat{\lambda}_t^{(1)}$. The initial state smoothing is, for $t=k,\cdots,1$, 
    \begin{equation}
        \begin{split}
            \hat{x}_{t\vert n} &= \hat{x}_{t\vert t} - P_{t\vert t}^{\ast}\hat{\lambda}_t^{(0)} - P^{\infty}_{t\vert t}\hat{\lambda}_t^{(1)}.
        \end{split}
    \end{equation}
    with the recursion 
    \begin{equation}
        \begin{split}
            \hat{\lambda}_t^{(0)} &= \lr{L_t^{(0)}}^{\top} \hat{\lambda}_{t+1}^{(0)}, \\
            \hat{\lambda}_t^{(1)} &= \frac{v_t}{f_t^{\infty}}(T_{s,k+1})^{\top} + (L_t^{(0)})^{\top}\hat{\lambda}_{t+1}^{(1)} + (L_t^{(1)})^{\top}\hat{\lambda}_{t+1}^{(0)},
        \end{split}
    \end{equation}
    where $L_t^{(0)} := \lr{I_k - \frac{1}{f^{\infty}_t} K^{\infty}_t \bfz^{\top}} T_{s,k+1}$ and $L_t^{(1)}:=\lr{\frac{f_t^{\ast}}{(f_t^{\infty})^2} K_t^{\infty} \bfz^{\top} - \frac{1}{f_t^{\infty}} K_t^{\ast}\bfz^{\top}}T_{s,k+1}$. 

\begin{proof}
    For $t=k,\cdots,1$, $P_{t\vert t}^{\infty}\neq \boldsymbol{0}_k$, so the backward recursion for smoothed mean is $\hat{x}_{i\vert n} = \hat{x}_{i\vert i} + \lr{\kappa P_{i\vert i}^{\infty} + P_{i\vert i}^{\ast}} \hat{\lambda}_i$, where $\hat{\lambda}_i = -(T_{s,i})^{\top} v_i \bfz (f_i)^{-1} + (B_i T_{s,i})^{\top}\hat{\lambda}_{i+1}$ depends on the inverse of $f_i$. Based on the approximation of $(f_i)^{-1} = \frac{1}{\kappa} (f_i^{\infty})^{-1} - \frac{1}{\kappa^2} f_i^{\ast} (f_i^{\infty})^{-2}$, 
    \begin{equation}
        \begin{split}
            B_i =& I_k - (\kappa K_i^{\infty} + K_i^{\ast}) \bfz^{\top} (\frac{1}{\kappa} (f_i^{\infty})^{-1} - \frac{1}{\kappa^2} f_i^{\ast} (f_i^{\infty})^{-2}) \\
            =& I_k - K^{\infty}_i \bfz^{\top}\frac{1}{f^{\infty}_i} - \frac{1}{\kappa}K^{\ast}_i \bfz^{\top} \frac{1}{f_i^{\infty}} + \frac{1}{\kappa} K^{\infty}_i \bfz^{\top} \frac{f_i^{\ast}}{(f_i^{\infty})^2} + \frac{1}{\kappa^2} K^{\ast}_i \bfz^{\top} \frac{f_i^{\ast}}{(f_i^{\infty})^2}, \\
            \hat{\lambda}_i =& -(T_{s,i})^{\top} v_i \bfz \lr{ \frac{1}{\kappa} (f_i^{\infty})^{-1} - \frac{1}{\kappa^2} f_i^{\ast} (f_i^{\infty})^{-2}} + (B_i T_{s,i})^{\top}\hat{\lambda}_{i+1} \\
            =& -\frac{1}{\kappa} (T_{s,i})^{\top} \bfz \frac{v_i}{f_i^{\infty}} + \frac{1}{\kappa^2}(T_{s,i})^{\top} \bfz \frac{v_i f_i^{\ast}}{(f_i^{\infty})^2} + (B_i T_{s,i})^{\top}\hat{\lambda}_{i+1} \\
            =& (T_{s,i})^{\top} \lr{I_k - \frac{1}{f^{\infty}_i}\bfz (K^{\infty}_i)^{\top}} \hat{\lambda}_{i+1} \\
            &+ \frac{1}{\kappa} \frac{v_i}{f_i^{\infty}}(T_{s,i})^{\top} \bfz + \frac{1}{\kappa} (T_{s,i})^{\top} \lr{\frac{f_i^{\ast}}{(f_i^{\infty})^2} \bfz (K_i^{\infty})^{\top} - \frac{1}{f_i^{\infty}}\bfz (K_i^{\ast})^{\top}} \hat{\lambda}_{i+1} + O(\kappa^{-2}).
        \end{split}
    \end{equation}
    Let $\hat{\lambda}_i := \hat{\lambda}_i^{(0)} + \frac{1}{\kappa}\hat{\lambda}_i^{(1)}$, so that 
    \begin{equation}
        \begin{split}
            \hat{\lambda}_i =& (T_{s,i})^{\top} \lr{I_k - \frac{1}{f^{\infty}_i}\bfz (K^{\infty}_i)^{\top}} \lr{\hat{\lambda}_{i+1}^{(0)} + \frac{1}{\kappa}\hat{\lambda}_{i+1}^{(1)}} \\
            &+ \frac{1}{\kappa} \frac{v_i}{f_i^{\infty}}(T_{s,i})^{\top} \bfz + \frac{1}{\kappa} \lr{(T_{s,i})^{\top} \lr{\frac{f_i^{\ast}}{(f_i^{\infty})^2} \bfz (K_i^{\infty})^{\top} - \frac{1}{f_i^{\infty}}\bfz (K_i^{\ast})^{\top}} \lr{\hat{\lambda}_{i+1}^{(0)} + \frac{1}{\kappa}\hat{\lambda}_{i+1}^{(1)}} } \\
            =& (T_{s,i})^{\top} \lr{I_k - \frac{1}{f^{\infty}_i}\bfz (K^{\infty}_i)^{\top}} \hat{\lambda}_{i+1}^{(0)} \\
            &+ \frac{1}{\kappa} (T_{s,i})^{\top} \lr{I_k - \frac{1}{f^{\infty}_i}\bfz (K^{\infty}_i)^{\top}}\hat{\lambda}_{i+1}^{(1)} + \frac{1}{\kappa} \frac{v_i}{f_i^{\infty}}(T_{s,i})^{\top} \bfz \\
            &+ \frac{1}{\kappa} (T_{s,i})^{\top} \lr{\frac{f_i^{\ast}}{(f_i^{\infty})^2} \bfz (K_i^{\infty})^{\top} - \frac{1}{f_i^{\infty}}\bfz (K_i^{\ast})^{\top}}\hat{\lambda}_{i+1}^{(0)} + O(\kappa^{-2}).
        \end{split}
    \end{equation} 
    Let $L_t^{(0)} := \lr{I_k - \frac{1}{f^{\infty}_i} K^{\infty}_i \bfz^{\top}} T_{s,i}$ and $L_t^{(1)}:=\lr{\frac{f_i^{\ast}}{(f_i^{\infty})^2} K_i^{\infty} \bfz^{\top} - \frac{1}{f_i^{\infty}} K_i^{\ast}\bfz^{\top}}T_{s,i}$, and then
    \begin{equation}
        \begin{split}
            \hat{\lambda}_i &= (L_t^{(0)})^{\top} \hat{\lambda}_{i+1}^{(0)} + \frac{1}{\kappa} \lr{\frac{v_i}{f_i^{\infty}}(T_{s,i})^{\top} + (L_t^{(0)})^{\top}\hat{\lambda}_{i+1}^{(1)} + (L_t^{(1)})^{\top}\hat{\lambda}_{i+1}^{(0)}}, \\
            \hat{\lambda}_i^{(0)} &= \lr{L_t^{(0)}}^{\top} \hat{\lambda}_{i+1}^{(0)}, \\
            \hat{\lambda}_i^{(1)} &= \frac{v_i}{f_i^{\infty}}(T_{s,i})^{\top} + (L_t^{(0)})^{\top}\hat{\lambda}_{i+1}^{(1)} + (L_t^{(1)})^{\top}\hat{\lambda}_{i+1}^{(0)}. 
        \end{split}
    \end{equation}
    Therefore, 
    \begin{equation}
        \begin{split}
            \hat{x}_{i\vert n} &= \hat{x}_{i\vert i} - P_{i\vert i} \hat{\lambda}_i, \\
            &= \hat{x}_{i\vert i} - \lr{\kappa P_{i\vert i}^{\infty} + P_{i\vert i}^{\ast}} \lr{\hat{\lambda}_i^{(0)} + \frac{1}{\kappa}\hat{\lambda}_i^{(1)}} \\
            &= \hat{x}_{i\vert i} - \kappa P^{\infty}_{i\vert i} \hat{\lambda}_i^{(0)} - P_{i\vert i}^{\ast}\hat{\lambda}_i^{(0)} - P^{\infty}_{i\vert i}\hat{\lambda}_i^{(1)} + O(\kappa^{-1}), 
        \end{split}
    \end{equation}
    where $P^{\infty}_{i\vert i} \hat{\lambda}_i^{(0)}=0$ for all $i$. So as $\kappa\to\infty$, we have
    \begin{equation}
        \begin{split}
            \hat{x}_{i\vert n} &= \hat{x}_{i\vert i} - P_{i\vert i}^{\ast}\hat{\lambda}_i^{(0)} - P^{\infty}_{i\vert i}\hat{\lambda}_i^{(1)} \\
            \hat{\lambda}_i^{(0)} &= (T_{s,i})^{\top}\lr{I_k - \frac{1}{f^{\infty}_i} K^{\infty}_i \bfz^{\top}}^{\top} \hat{\lambda}_{i+1}^{(0)}, \\
            \hat{\lambda}_i^{(1)} &= \frac{v_i}{f_i^{\infty}}(T_{s,i})^{\top} + (T_{s,i})^{\top}\lr{I_k - \frac{1}{f^{\infty}_i} K^{\infty}_i \bfz^{\top}}^{\top} \hat{\lambda}_{i+1}^{(1)} + (T_{s,i})^{\top}\lr{\frac{f_i^{\ast}}{(f_i^{\infty})^2} K_i^{\infty} \bfz^{\top} - \frac{1}{f_i^{\infty}} K_i^{\ast}\bfz^{\top}}^{\top}\hat{\lambda}_{i+1}^{(0)}.
        \end{split}
    \end{equation}
\end{proof}
\end{lemma}

\subsection{Derivation of the consensus ADMM updates}
\label{sec:admm-deriv}

Here is the derivation of steps in the general framework of consensus ADMM on paths in \cref{sec:bg}.

Revisit the scaled Lagrangian problem:
\begin{align}
  \calL_{\rho,\gamma}(\bftheta, \calA, \calZ, \bfu, \bfv) &= 
  \sum_{j=1}^J \left[ \bfw^\top \bfS_j^\top\bfS_j \ell(\bfS^\top_j \bfz_{j}) + 
  \lambda_j   h_j(D^{(1)} \bfalpha)
  + \frac{\rho}{2}\snorm{\bfalpha_j - D^{(k)}_{\bfx_j}\bfz_j + \bfu_j}_2^2 - \frac{\rho}{2}\snorm{\bfu_j}_2^2\right. \\
   &\quad \left. +
   \frac{\gamma}{2}\snorm{\bfz_j - \bfS_j\bftheta + \bfv_j}_2^2 - \frac{\gamma}{2}\snorm{\bfv_j}_2^2\right],
\end{align}

The ADMM decomposition involves the following updates:
\begin{subequations}
\label{eq:admm-consensus-deriv}
\begin{align}
\label{eq:admm-quadratic-deriv}
\bfz_j^{+} &\leftarrow \Argmin{\bfz_j} 
\bfw^\top \bfS_j^\top\bfS_j \ell(\bfS_j^\top\bfz_j) 
+ \frac{\gamma}{2}\snorm{\bfz_j - \bfS_j\bftheta  + \bfv_j}_2^2
+ \frac{\rho}{2}\snorm{D_{\bfx_j}^{(k)}\bfz_j - (\bfalpha_j + \bfu_j)}_2^2, 
\quad j = 1, \ldots, J,\\
\label{eq:admm-penalty-deriv}
\bfalpha_j^{+} &\leftarrow \Argmin{\bfalpha_j} 
\lambda_j h_j(D^{(1)}\bfalpha_j) +  
\frac{\rho}{2}\snorm{D_{\bfx_j}^{(k)}\bfz_j^{+} - (\bfalpha_j + \bfu_j)}_2^2, 
\quad j = 1, \ldots, J,\\
\label{eq:admm-dual-u-deriv}
\bfu_j^{+} &\leftarrow \Argmax{\bfu_j} \snorm{\bfalpha_j - D^{(k)}_{\bfx_j}\bfz_j + \bfu_j}_2^2 - \snorm{\bfu_j}_2^2, 
\quad j = 1, \ldots, J,\\
\label{eq:admm-consensus-theta-deriv}
\bftheta^{+} &\leftarrow \Argmin{\bftheta} \sum_{j=1}^J \snorm{\bfz_j - \bfS_j\bftheta + \bfv_j}_2^2,\\
\label{eq:admm-dual-vv-deriv} 
\bfv_j^{+} &\leftarrow \Argmax{\bfv_j} \snorm{\bfz_j^{+} - \bfS_j\bftheta^{+} + \bfv_j}_2^2 - \snorm{\bfv_j}_2^2, 
\quad j = 1, \ldots, J.
\end{align}
\end{subequations}

The $\bfu_j^{+}$ and $\bfv_j^{+}$ steps are both dual ascents and have closed-form solutions:
\begin{align}
\bfu_j^{+} &\leftarrow \bfu_j + \bfalpha_j^{+} - D^{(k)}_{\bfx_j}\bfz_j^{+},
\quad j = 1, \ldots, J,\\
\bfv_j^{+} &\leftarrow \bfv_j + \bfz_j^{+} - \bfS_j\bftheta^{+},
\quad j = 1, \ldots, J.
\end{align}

The $\bftheta^{+}$ step is also a least squares problem with the derivation written as:
\begin{align}
    \sum_{j=1}^{J} \bfS_j^\top \lr{\bfS_j\ \bftheta - \bfz_j^{+} - \bfv_j}.
\end{align}
and the closed-form solution yields:
\begin{align}
\bftheta^{+} &\leftarrow \bfW \sum_{j=1}^J \bfS_j^\top (\bfz_j^{+} + \bfv_j),
\end{align} 
where $\bfW = \big(\sum_{j=1}^J \bfS_j^\top \bfS_j\big)^{-1} = \diag(\bfw)$
is a diagonal matrix whose entries are the reciprocals of the occurrence
counts of each node across all paths.

\section{Details of the algorithms}
\label{sec:append-algo}

The main KFS algorithm (\cref{alg:kf-algo}) delegates the first $k$
time steps to a diffuse initialization subroutine and the corresponding
backward pass to a diffuse smoothing subroutine.
\Cref{alg:initial-diffuse} details the diffuse forward filter for
$t=1,\ldots,k$, which decomposes the state covariance into a diffuse
component $P^{\infty}$ and a proper component $P^{\ast}$
following \citet[Chap.~5]{DurbinKoopman2001}.
\Cref{alg:initial-smooth} performs the corresponding backward
smoothing for $t=k,\ldots,1$, propagating a pair of auxiliary vectors
$\boldsymbol{\xi}^{(0)}$ and $\boldsymbol{\xi}^{(1)}$ that account
for the two covariance components.
\label{sec:linsys-algo}

\begin{algorithm2e}[t]
\DontPrintSemicolon
\SetAlgoLined
\caption[Diffuse initialization]{Diffuse initialization for $t=1,\ldots,k$.}
\label{alg:initial-diffuse}
\KwIn{$k$; $\widetilde{y}_1,\ldots,\widetilde{y}_k$;
  transition $\bfM_{t-1}$ and noise $\sigma_{\eta,t}^2,\resvart$
  as in~\cref{eq:scaled-state-model}.}
\KwOut{$\hat{\bfvt}_{t|t},\; P_{t|t}^{\infty},\;
  P_{t|t}^{\ast},\; \nu_t,\; f_t^{\infty},\; f_t^{\ast}$
  for $t=1,\ldots,k$.}
\BlankLine
$\hat{\bfvt}_{0|0}\leftarrow \mathbf{0}$\;
$P_{0|0}^{\infty}\leftarrow I_k$\;
$P_{0|0}^{\ast}\leftarrow \mathbf{0}$\;
\BlankLine
\For{$t = 1$ \KwTo $k$}{
  $\hat{\bfvt}_{t|t-1} \leftarrow \bfM_{t-1}\,\hat{\bfvt}_{t-1|t-1}$
    \tcp{$\bfc_{t-1}=\boldsymbol{0}$ in diffuse phase}
  $P_{t|t-1}^{\infty} \leftarrow \bfM_{t-1}\,P_{t-1|t-1}^{\infty}\,\bfM_{t-1}^{\top}$\;
  $P_{t|t-1}^{\ast} \leftarrow \bfM_{t-1}\,P_{t-1|t-1}^{\ast}\,\bfM_{t-1}^{\top}
    + \sigma_{\eta,t}^2\,\bfe_1\bfe_1^{\top}$\;
  \BlankLine
  $K_t^{\infty} \leftarrow P_{t|t-1}^{\infty}\,\bfe_1$\;
  $K_t^{\ast} \leftarrow P_{t|t-1}^{\ast}\,\bfe_1$\;
  $f_t^{\infty} \leftarrow \bfe_1^{\top}K_t^{\infty}$\;
  $f_t^{\ast} \leftarrow \bfe_1^{\top}K_t^{\ast} + \resvart$\;
  $\nu_t \leftarrow \widetilde{y}_t - \bfe_1^{\top}\hat{\bfvt}_{t|t-1}$\;
  \BlankLine
  $\hat{\bfvt}_{t|t} \leftarrow \hat{\bfvt}_{t|t-1}
    + (f_t^{\infty})^{-1}\,K_t^{\infty}\,\nu_t$\;
  $P_{t|t}^{\infty} \leftarrow P_{t|t-1}^{\infty}
    - (f_t^{\infty})^{-1}\,K_t^{\infty}(K_t^{\infty})^{\top}$\;
  $P_{t|t}^{\ast} \leftarrow P_{t|t-1}^{\ast}
    - (f_t^{\infty})^{-1}\,K_t^{\infty}(K_t^{\ast})^{\top}
    - (f_t^{\infty})^{-1}\,K_t^{\ast}(K_t^{\infty})^{\top}
    + f_t^{\ast}\,(f_t^{\infty})^{-2}\,
      K_t^{\infty}(K_t^{\infty})^{\top}$\;
}
\end{algorithm2e}

\begin{algorithm2e}[t]
\DontPrintSemicolon
\SetAlgoLined
\caption[Diffuse initial-state smoothing]{Diffuse
  initial-state smoothing for $t=k,\ldots,1$.}
\label{alg:initial-smooth}
\KwIn{Filtered quantities from \cref{alg:initial-diffuse}:
  $\hat{\bfvt}_{t|t}$, $P_{t|t}^{\infty}$, $P_{t|t}^{\ast}$,
  $\nu_t$, $f_t^{\infty}$, $f_t^{\ast}$, $K_t^{\infty}$, $K_t^{\ast}$
  for $t=1,\ldots,k$; backward vector $\boldsymbol{\xi}_{k}$ from
  the standard MBF smoothing.}
\KwOut{$\hat{\bfvt}_{t|n}$ for $t=k,\ldots,1$.}
\BlankLine
$\boldsymbol{\xi}_{k}^{(0)}\leftarrow\boldsymbol{\xi}_{k}$\;
$\boldsymbol{\xi}_{k}^{(1)}\leftarrow\mathbf{0}$\;
\BlankLine
\For{$t = k$ \KwTo $1$}{
  $\hat{\bfvt}_{t|n} \leftarrow \hat{\bfvt}_{t|t}
    - P_{t|t}^{\ast}\,\boldsymbol{\xi}_t^{(0)}
    - P_{t|t}^{\infty}\,\boldsymbol{\xi}_t^{(1)}$\;
  \BlankLine
  $L_t^{(0)} \leftarrow
    \bigl(I_k - (f_t^{\infty})^{-1}\,K_t^{\infty}\,\bfe_1^{\top}\bigr)
    \,\bfM_{t-1}$\;
  $L_t^{(1)} \leftarrow
    \bigl(f_t^{\ast}\,(f_t^{\infty})^{-2}\,K_t^{\infty}\,\bfe_1^{\top}
    - (f_t^{\infty})^{-1}\,K_t^{\ast}\,\bfe_1^{\top}\bigr)
    \,\bfM_{t-1}$\;
  \BlankLine
  $\boldsymbol{\xi}_{t-1}^{(0)} \leftarrow
    (L_t^{(0)})^{\top}\,\boldsymbol{\xi}_t^{(0)}$\;
  $\boldsymbol{\xi}_{t-1}^{(1)} \leftarrow
    (\nu_t / f_t^{\infty})\,\bfM_{t-1}^{\top}\,\bfe_1
    + (L_t^{(0)})^{\top}\,\boldsymbol{\xi}_t^{(1)}
    + (L_t^{(1)})^{\top}\,\boldsymbol{\xi}_t^{(0)}$\;
}
\end{algorithm2e}

For the single-path trend filtering problem in~\cref{eq:tf},
the ADMM framework reduces to a three-block iteration:
a $\bftheta$-step solved by KFS (\cref{alg:kf-algo}),
an auxiliary-variable step solved by soft-thresholding, and
a dual-variable update.
\Cref{alg:admm-tf} gives the standard ADMM version with
auxiliary variable $\bfa := \Dkk\bftheta$, and
\cref{alg:admm-tf-spec} gives the specialized variant of
\citet{ramdas2016fast} with auxiliary variable
$\bfa := \Dk\bftheta$, which yields faster convergence per
iteration.

\begin{algorithm2e}[t]
\DontPrintSemicolon
\SetAlgoLined
\caption[ADMM for TF on lines]{ADMM for trend filtering on lines in \cref{eq:tf}.}
\label{alg:admm-tf}
\KwIn{Observed signals $\bfy$, divided difference matrix $\Dkk\in\bbR^{(n-k-1)\times n}$, maximum iterations $M$, tuning parameter $\lambda$, tolerance $\epsilon$.}
\KwOut{Estimates $\hat{\bftheta} = \{\hat{\theta}_t\}_{t=1}^n$.}
\BlankLine
$(\bfz,\resvar,T_{s},Q_{s},\bfa^{0},\bfu^{0},\rho) \leftarrow \mathrm{Initialize}(\bfy,\Dkk,\lambda)$\;
\For{$i = 1$ \KwTo $M$}{
    $\bftheta^{i} \leftarrow \mathrm{KFS}(\bfy,\bfz,\resvar,\{T_{s,t}\}_{t=1}^n,\{Q_{s,t}\}_{t=1}^n)$\;
    $\bfa^{i} \leftarrow \mathrm{Soft}(\bfa, \Dkk\bftheta^{i} - \bfu^{i-1})$\;
    $\bfu^{i} \leftarrow \bfu^{i-1} + \bfa^{i} - \Dkk \bftheta^{i}$\;
    \BlankLine
    $r \leftarrow \snorm{\Dkk \bftheta^{i} - \bfa^{i}} / (n-k-1)$
      \tcp*{primal residual}
    $s \leftarrow \rho \snorm{\Dkkt(\bfa^{i}-\bfa^{i-1})} / n$
      \tcp*{dual residual}
    \If{$r < \epsilon$ and $s < \epsilon$}{
      \textbf{break}\;
    }
}
\KwRet{$\bftheta$}
\end{algorithm2e}

\begin{algorithm2e}[t]
\DontPrintSemicolon
\SetAlgoLined
\caption[Specialized ADMM for TF on lines]{Specialized ADMM for trend filtering on lines in \cref{eq:tf}.}
\label{alg:admm-tf-spec}
\KwIn{Observed signals $\bfy$, divided difference matrix $\Dk\in\bbR^{(n-k)\times n}$, maximum iterations $M$, tuning parameter $\lambda$, tolerance $\epsilon$.}
\KwOut{Estimates $\hat{\bftheta} = \{\hat{\theta}_t\}_{t=1}^n$.}
\BlankLine
$(\bfz,\resvar,T_{s},Q_{s},\bfa^{0},\bfu^{0},\rho) \leftarrow \mathrm{Initialize}(\bfy,\Dk,\lambda)$\;
\For{$i = 1$ \KwTo $M$}{
    $\bftheta^{i} \leftarrow \mathrm{KFS}(\bfy,\bfz,\resvar,\{T_{s,t}\}_{t=1}^n,\{Q_{s,t}\}_{t=1}^n)$\;
    $\bfa^{i} \leftarrow \mathrm{Soft}(\bfa, \Dk\bftheta^{i} - \bfu^{i-1})$\;
    $\bfu^{i} \leftarrow \bfu^{i-1} + \bfa^{i} - \Dk \bftheta^{i}$\;
    \BlankLine
    $r \leftarrow \snorm{\Dk \bftheta^{i} - \bfa^{i}} / (n-k)$
      \tcp*{primal residual}
    $s \leftarrow \rho \snorm{\Dkt(\bfa^{i}-\bfa^{i-1})} / n$
      \tcp*{dual residual}
    \If{$r < \epsilon$ and $s < \epsilon$}{
      \textbf{break}\;
    }
}
\KwRet{$\bftheta$}
\end{algorithm2e}

\section{More details on the experimental results}
\label{sec:exp-acc}

\begin{figure}[t]
  \centering
  \includegraphics[width=\linewidth]{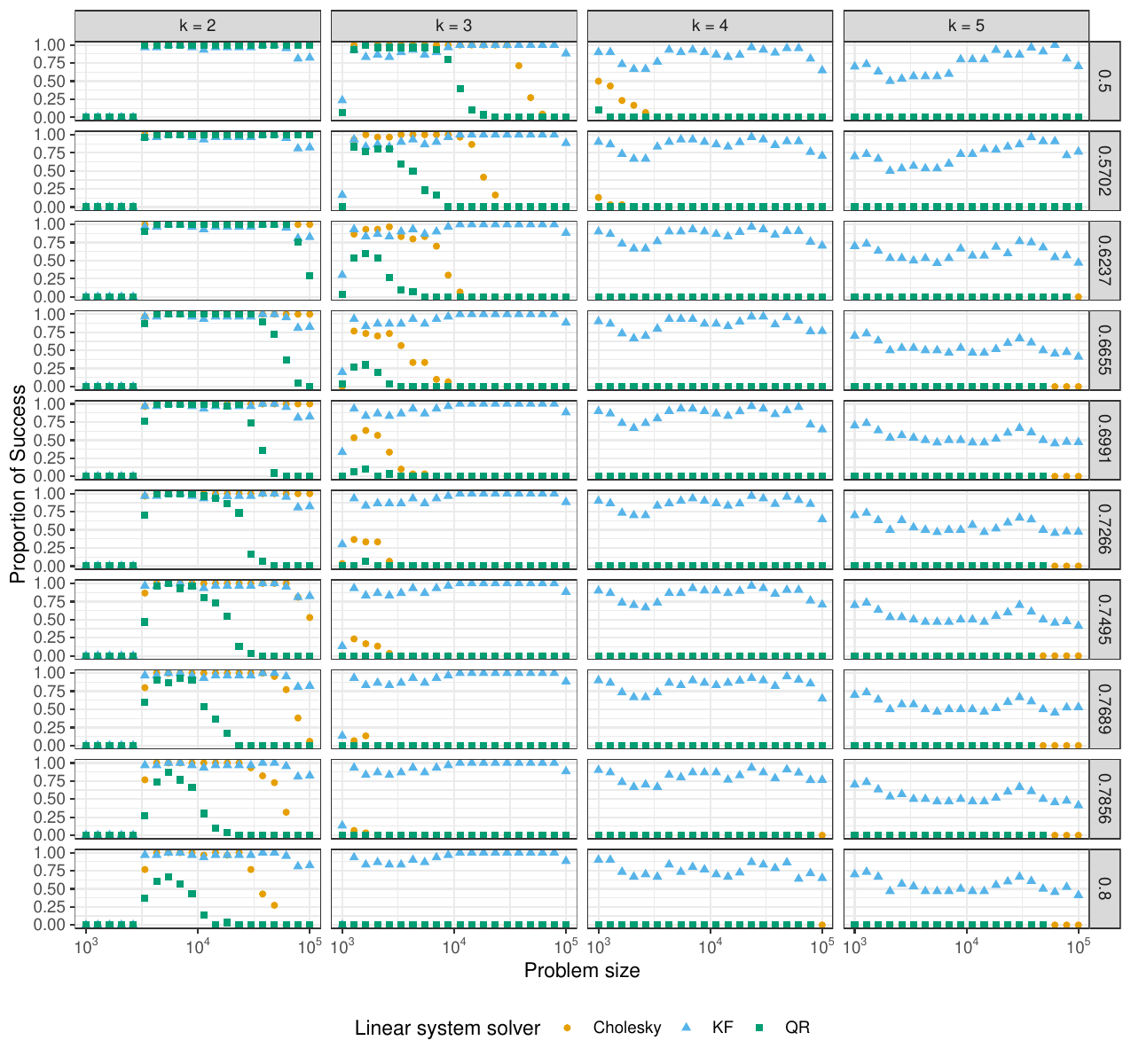}
  \caption{Proportion of correct estimation.}
  \label{fig:prop-success}
\end{figure}

This section provides additional experimental details supporting
\cref{sec:exp}. Beyond relative MAE, we also record MSE, relative MSE, MAE,
and the proportion of correct estimation (PCE). Writing
$\hat{\bftheta}$ for the estimated signal and $\bftheta$ for the truth,
\begin{equation}
  \begin{split}
    \text{MSE} &= \sum_{i=1}^n (\hat{\theta}_i-\theta_i)^2, \quad
    \text{Relative MSE} = \frac{\text{MSE}}{\sqrt{\sum_{i=1}^n \theta_i^2}}, \\
    \text{MAE} &= \sum_{i=1}^n \lvert \hat{\theta}_i-\theta_i\rvert, \quad
    \text{Relative MAE} = \frac{\text{MAE}}{\sqrt{\sum_{i=1}^n \lvert \theta_i\rvert}}.
  \end{split}
\end{equation}
A coordinate is counted as correctly estimated if
$\lvert \hat{\theta}_i - \theta_i \rvert < \tau_o$, where $\tau_o=0.01$, and
\begin{equation}
  \text{PCE} = \frac{1}{n}\sum_{i=1}^n \onevec\left\{\lvert \hat{\theta}_i - \theta_i \rvert < \tau_o\right\}.
\end{equation}
\cref{fig:prop-success} reports PCE across problem configurations.
MSE, relative MSE, and MAE lead to the same qualitative ranking of solvers
as relative MAE.

\end{document}